\documentclass[11pt,a4paper]{article}
\usepackage[T1]{fontenc}
\usepackage[utf8]{inputenc}
\usepackage[numbers,sort&compress]{natbib}
\usepackage{lmodern}
\usepackage{array,longtable}
\usepackage{placeins}
\usepackage{authblk} 

\newcommand{\hospital}{a retrospective hospital cohort in China}
\newcommand{\paperTitle}{Continuous Quantification of Intervertebral Disc Degeneration on T2-Weighted MRI Using Interpretable Additive Models}
\usepackage[a4paper,margin=1in]{geometry}
\usepackage[hyphens]{url}
\usepackage{graphicx}
\usepackage[font=small,labelfont=bf,labelsep=space]{caption}
\usepackage{algorithm}
\usepackage{algorithmic}
\usepackage{amsmath,amssymb,bm}
\usepackage{booktabs}
\usepackage{float}
\usepackage{chngcntr}
\usepackage[colorlinks=true,linkcolor=blue,citecolor=blue,urlcolor=blue]{hyperref}
\usepackage{microtype}
\title{\paperTitle}

\author[1,\dag]{Shichen Shangguan}
\author[1,\dag]{Junyi Hu}
\author[1]{Fuan Zhi}
\author[2]{Jie Zhao}
\author[2,*]{Han Qiao}
\author[1,*]{Yimin Wei}

\affil[1]{School of Mathematical Sciences, Fudan University, 220 Handan Road, Shanghai 200433, China}
\affil[2]{Department of Orthopaedic Surgery, Shanghai Ninth People's Hospital, Shanghai Jiao Tong University School of Medicine, 639 Zhizaoju Road, Shanghai 200011, China}

\date{}

\begin{document}
	
	\hypersetup{
		pdftitle={Continuous Quantification of Intervertebral Disc Degeneration on T2-Weighted MRI Using Interpretable Additive Models},
		pdfauthor={Shichen Shangguan, Junyi Hu, Fuan Zhi, Jie Zhao, Han Qiao, Yimin Wei},
		pdfsubject={Retrospective imaging informatics study},
		pdfkeywords={Pfirrmann; MRI; reproducibility}
	}
	
	\maketitle

	\begingroup
	\renewcommand\thefootnote{}
	\footnote{\hspace{-1.8em}\textsuperscript{\dag}These authors contributed equally to this work.\\
		\textsuperscript{*}Corresponding authors: Han Qiao (\href{mailto:betterchiao@sjtu.edu.cn}{betterchiao@sjtu.edu.cn}); Yimin Wei (\href{mailto:ymwei@fudan.edu.cn}{ymwei@fudan.edu.cn}).}
	\addtocounter{footnote}{-1}
	\endgroup

\begin{abstract}
Pfirrmann grades summarize lumbar disc degeneration in five categories. We evaluated the interpretability of a continuous score derived from sagittal T2-weighted magnetic resonance imaging and its stability under image perturbation and across data sources. This retrospective study included 774 patients and 2,322 discs from a hospital cohort and two public datasets. An additive ordinal model combined clinical measurements, radiomic features, deep features and tensor descriptors from a single sequence. Feature contributions sum to a latent score that maps to an expected Pfirrmann grade. Across five repeated patient-grouped five-fold evaluations, mean quadratic-weighted kappa was 0.870 and mean absolute grade error was 0.240. In the original analysis, the original images and eight controlled perturbations yielded intraclass correlation coefficients of 0.949 for the continuous score and 0.902 for its decoded grade; mean absolute score drift was 0.232 grade units. Leaving one source out reduced pooled accuracy to 0.519. Refitting decision cutpoints using 20 labelled target patients increased accuracy on two sources but decreased it on the hospital cohort. In retrospective selective prediction, accuracy among retained discs was 0.839 at approximately 80\% coverage. The model linked grading to explicit feature contributions and produced a continuous score with greater perturbation stability than its decoded grade.
\end{abstract}


\section{Introduction}
Low back pain is a leading cause of disability worldwide \citep{hartvigsen2018lbp,gbd2023lbp}, and intervertebral disc (IVD) degeneration is one of its principal structural substrates, routinely assessed on T2-weighted magnetic resonance imaging (MRI) \citep{pfirrmann2001,adams2006degeneration,murto2023reliability,waldenberg2018histogram,griffith2007modified}. Degeneration is scored with the Pfirrmann system, a five-level ordinal scale used in clinical communication. Its broad categories group discs with heterogeneous appearances, and longitudinal changes can fall below a grade threshold. Reader agreement is weakest at the boundary between grades III and IV.

Previous approaches derive continuous measures from either learned representations or explicit image measurements. End-to-end deep models can regress fine-grained parameters and derive grades from them \citep{zheng2022bianquenet}, although the evidence underlying a score may be difficult to inspect. Inherently interpretable models make that evidence part of the model itself \citep{rudin2019stop}. Handcrafted and radiomic descriptors offer explicit measurements, but sensitivity to segmentation, registration and intensity noise can limit their reproducibility \citep{zwanenburg2019perturbation,roy2020radiomics,traverso2018repeatability}.

\begin{figure}[t]
\centering
\includegraphics[width=\textwidth]{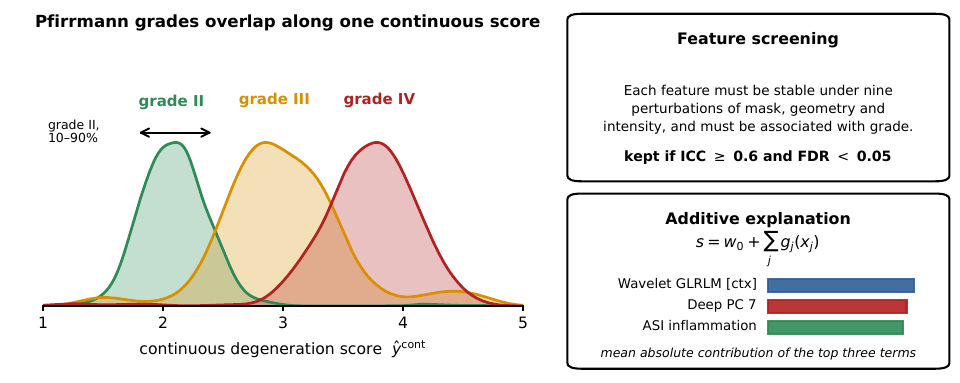}
\caption{Per-grade score distributions and additive feature contributions. The screening conditions comprise eight perturbations and the original image. Available prespecified clinical descriptors are added after automatic ICC/FDR screening. The latent score is an exact sum of feature contributions}
\label{fig:teaser}
\end{figure}

We examine a continuous Pfirrmann score as an auditable imaging measurement (Fig.~\ref{fig:teaser}). Rank-consistent ordinal regression (CORAL) \citep{cao2020rank} maps a scalar latent score to cumulative grade probabilities whose expected rank lies in $[1,5]$. A neural additive model (ProtoNAM) \citep{agarwal2021nam,xiong2024protonam} decomposes the latent score into feature contributions. The inputs are single-sequence, multi-category imaging features: clinical measurements, radiomics, deep representations and tensor descriptors. Automatic selection combines perturbation stability and grade association within training patients; available prespecified clinical descriptors are then added. We use patient-grouped evaluation to assess agreement with reference grades \citep{varoquaux2018cv,varoquaux2022evaluation}.

We assess how individual image measurements contribute to the latent score, measure output stability under eight controlled perturbations, and compare grading agreement across source-held-out evaluations. Selective prediction simulates referral of uncertain discs for review using retrospective predictions.

Generalized additive models represent nonlinear relationships through per-feature shape functions \citep{agarwal2021nam,lou2013ga2m,caruana2015intelligible,chang2022nodegam,xu2022snam}; ProtoNAM \citep{xiong2024protonam} adds prototype encoding and hierarchical shape learning. We use this model family to make individual feature contributions available for inspection \citep{rudin2019stop}. Inputs undergo reliability screening, with prespecified clinical descriptors retained for interpretation. CORAL \citep{cao2020rank} shares one scalar score across $K{-}1$ ordered sub-tasks, ensuring monotone cumulative probabilities. CORN \citep{shi2021corn} uses conditional probabilities and relaxes weight-sharing. We use CORAL because its shared score defines the continuous axis. Classical ordinal regression and additive modelling provide the statistical foundations \citep{mccullagh1980ordinal,hastie1986gam}.

IBSI standardizes radiomic feature definitions \citep{zwanenburg2020ibsi,vangriethuysen2017pyradiomics,lambin2012radiomics,gillies2016radiomics}. Perturbation-based ICC measures feature stability under noise, rotation, translation and contour randomization \citep{zwanenburg2019perturbation,roy2020radiomics,traverso2018repeatability}. We pair it with FDR-controlled relevance \citep{benjamini1995fdr,koo2016icc} and stability selection \citep{meinshausen2010stability}. 

For grading, SpineNet provides saliency maps \citep{jamaludin2017spinenet,windsor2024spinenetv2} and Zheng et al.~\citep{zheng2022bianquenet} regress a continuous score with a deep network; on related public data, Patil et al.~\citep{patil2026spider}, Minin et al.~\citep{minin2025spinescan} and Natalia et al.~\citep{natalia2024} classify Pfirrmann grades, and McSweeney et al.~\citep{mcsweeney2025robust} pair perturbation-ICC screening with sparse PLS, which corresponds to our sPLSDA baseline. Our model combines four feature categories in an additive ordinal score. We evaluate the reproducibility of both the input features and the resulting continuous score. PCA and tensor representations reduce correlated imaging dimensions \citep{jolliffe2016pca,haralick1973texture,wang2022nonlocal}. MRI heterogeneity and the prevalence of degenerative findings in asymptomatic adults inform the interpretation of these measurements \citep{brinjikji2015asymptomatic,brinjikji2015symptomatic,salamat2016quantitative,murto2023reliability,waldenberg2018histogram}.

\section{Materials and Methods}
\begin{figure*}[t]
\centering
\includegraphics[width=\textwidth]{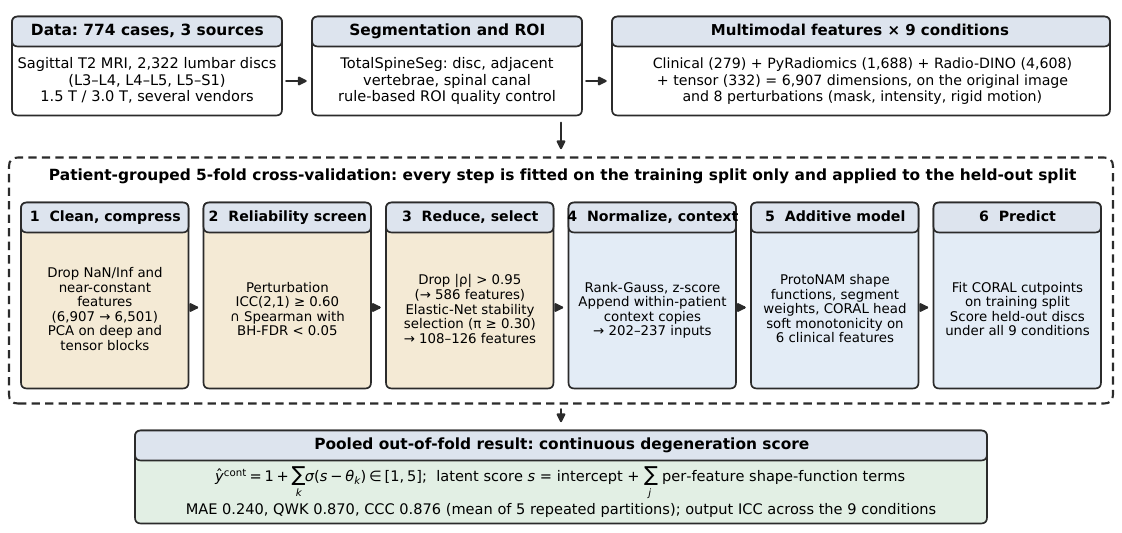}
\caption{Feature extraction and evaluation pipeline. The artwork's ``multimodal'' label denotes four feature categories from a single T2-weighted sequence. Feature fitting uses training patients; outer validation loss controls early stopping, and outer accuracy selects the checkpoint evaluated on those same patients. Context construction precedes fold-fitted normalization. The 108--126 features comprise the automatic set (at most 120) and available prespecified clinical descriptors. The five-run summary comprises a same-seed rerun and four additional runs. Sections~\ref{sec:screen} and \ref{sec:evaluation} describe the screening and evaluation procedures}
\label{fig:pipeline}
\end{figure*}

The study combined a hospital cohort and two public datasets in a pipeline for feature extraction, ordinal modelling and evaluation (Fig.~\ref{fig:pipeline}).

\subsection{Study cohort and reference grades}
\label{sec:cohort}
Of $827$ candidate sagittal T2-weighted MRI cases, $53$ were excluded by the mask-quality rules described below and $774$ were included: \hospital{} ($80$ patients/$240$ discs), SPIDER ($191$/$573$) \citep{vandergraaf2024spider} and Mendeley ($503$/$1{,}509$; $65.0\%$ of patients) \citep{sudirman2019mendeley}. Each patient contributed L3--L4, L4--L5 and L5--S1. The sources cover several vendors and 1.5\,T and 3.0\,T scanners with heterogeneous acquisition parameters (Appendix~\ref{app:data}). Reference Pfirrmann grades were those supplied with each source. Of $2{,}322$ discs, $163$, $944$, $497$, $539$ and $179$ were graded I--V, respectively ($7.0\%$, $40.7\%$, $21.4\%$, $23.2\%$ and $7.7\%$). Always predicting grade II yielded accuracy $0.407$ ($944/2{,}322$); predicting each source's majority grade yielded $0.413$. The pooled patient-grouped analysis mixed all three sources. We also conducted internal--external cross-validation by leaving one source out at a time.

\subsection{Problem formulation and the continuous axis}
\label{sec:axis}
Each disc sample is a pair $(i,\ell)$ (patient $i$, segment $\ell\in\{$L3--L4, L4--L5, L5--S1$\}$) with an ordinal label $y_{i,\ell}\in\{1,\dots,K\}$, $K{=}5$, and a feature vector $x_{i,\ell}$. A model emits a scalar latent score $s_{i,\ell}$. Following CORAL \citep{cao2020rank}, monotone thresholds $\theta_1<\dots<\theta_{K-1}$ turn the score into $K{-}1$ rank-consistent cumulative probabilities
\begin{equation}
\hat p_k(s_{i,\ell})=\Pr(y_{i,\ell}>k)=\sigma\!\big(\alpha\,(s_{i,\ell}-\theta_k)\big),\quad k=1,\dots,K{-}1,
\end{equation}
with sigmoid $\sigma$; the thresholds are parameterized as $\theta_1$ free and $\theta_k=\theta_{k-1}+\exp(\delta_k)$, so the ordering holds by construction. Because a single $s_{i,\ell}$ drives all $K{-}1$ thresholds, the probabilities are ordered (in our runs, $0$ of $2{,}322$ discs violate $\hat p_1\ge\dots\ge\hat p_{K-1}$), and the continuous degeneration score is the expected rank
\begin{equation}
\hat y^{\mathrm{cont}}_{i,\ell}=1+\sum_{k=1}^{K-1}\hat p_k(s_{i,\ell})\in[1,K].
\label{eq:cont}
\end{equation}
The main analysis decodes a discrete Pfirrmann grade using $\hat y_{i,\ell}=1+\sum_k \mathbf{1}[\hat p_k>0.5]$, which leaves $\hat y^{\mathrm{cont}}$ unchanged; Elastic Net uses grade boundaries at 1.5, 2.5, 3.5 and 4.5, whereas sPLSDA assigns the nearest class centre. The CORAL cutpoints $\theta_k$ are fitted on each training fold. This parameter fitting is distinct from post-hoc calibration of the probability decision threshold: the main tables use $0.5$ for models with cumulative probabilities, and pooled out-of-fold threshold analyses are reported only as calibration diagnostics. In Eq.~\eqref{eq:cont}, $\hat y^{\mathrm{cont}}$ is a strictly monotone function of the single latent score $s$, preserving the ordering of discs by $s$. Feature contributions sum to $s$ (Section~\ref{sec:model}); $\hat y^{\mathrm{cont}}$ is the fixed, feature-independent link $s\mapsto1+\sum_k\sigma(\alpha(s-\theta_k))$ applied to it. Attributions are exact in latent-score space; their expression in grade units follows this fixed monotone link.

\subsection{Segmentation and ROI construction}
\label{sec:roi}
\begin{figure}[t]
\centering
\includegraphics[width=0.99\columnwidth]{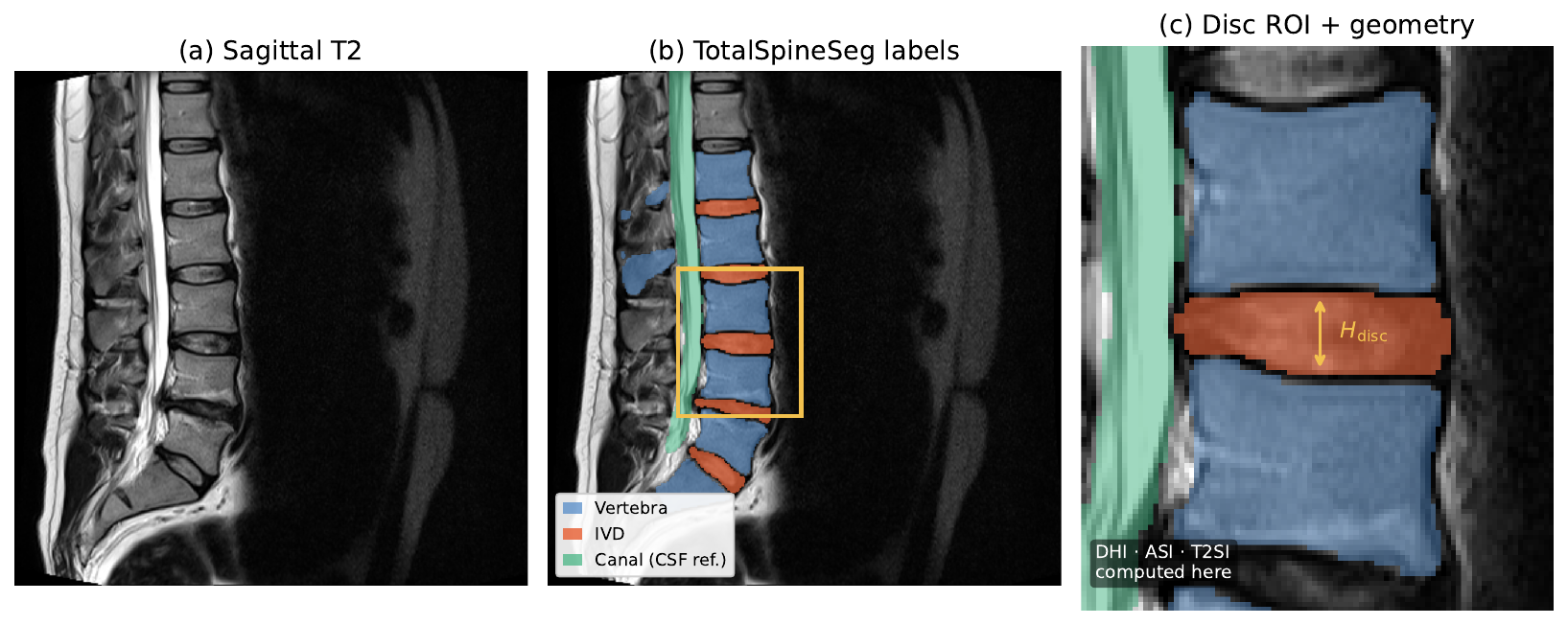}
\caption{Automatic ROI construction on a sagittal lumbar T2 scan: (a) raw image; (b) TotalSpineSeg labels for vertebral bodies, discs and the spinal canal; (c) a per-disc ROI with its adjacent vertebrae and canal reference, which supply the geometry and the CSF intensity reference for the clinical features (DHI, ASI, T2SI)}
\label{fig:seg}
\end{figure}

We obtain regions of interest (ROIs) for discs, adjacent vertebrae and the spinal canal automatically with TotalSpineSeg \citep{warszawer2025totalspineseg} (Fig.~\ref{fig:seg}). For each disc $(i,\ell)$ we retain the disc mask, the upper and lower vertebral masks, and the canal mask used as a cerebrospinal-fluid (CSF) intensity reference. A rule-based quality-control step flags empty or out-of-range masks, implausible centroids, missing neighbours and severe artefacts. We apply these rules before model fitting, excluding discs that fail hard rules and retaining those with mild boundary errors but recognizable structure for perturbation analysis. For 2D descriptors we resample the disc slice and its two neighbours to $512\times512$; 3D descriptors use an isotropic $1\,\mathrm{mm}^3$ ROI on the disc bounding-box centroid.

\subsection{Single-sequence, multi-category feature extraction}
\label{sec:feat}
On each disc we extract four feature categories from the same T2-weighted sequence, comprising $6{,}907$ candidate dimensions: clinical measurements, radiomics, deep features and tensor descriptors.

The $279$ clinical and classic descriptors quantify the image characteristics used in Pfirrmann grading: a disc-height index and width ratio from the disc and adjacent-vertebra masks, nucleus and annulus signal peaks from a two-component Gaussian mixture normalized to the CSF reference (ASI, T2SI), a box-counting fractal dimension of the Canny edges \citep{ma2020fractal}, a canal-stenosis ratio, and Gabor, Hu-moment, LBP, gradient-orientation and distance-transform descriptors. Definitions and formulas are given in Appendix~\ref{app:feat}.

The remaining categories comprise $1{,}688$ radiomic, $4{,}608$ deep and $332$ tensor features. Using the PyRadiomics library \citep{vangriethuysen2017pyradiomics} with IBSI-aligned feature definitions and the fixed configuration described in Appendix~\ref{app:feat}, we compute first-order, 3D-shape and texture-matrix families on the original image and on eight filter-derived images. For deep features, we render tri-orthogonal ROI slices and encode them with Radio-DINO, a ViT trained by self-supervision with DINO on RadImageNet \citep{zedda2025radiodino,mei2022radimagenet}, pooling last-layer patch tokens within the ROI mask for each view (Fig.~\ref{fig:deepapp}). Tensor features summarize the isotropic ROI by Tucker/HOSVD spectra, non-local low-rank patch descriptors and CP statistics \citep{kolda2009tensor}.

\subsection{Controlled perturbations and fold-internal screening}
\label{sec:screen}

For each disc we generate a family $\mathcal{T}=\{T_r\}_{r=0}^{8}$ of nine inputs comprising the original image and eight perturbations. These represent mask-boundary error (dilation, erosion), geometric variation (rotation, translation and their composition) and intensity variation (zero-mean Gaussian noise), with two triple compositions (Fig.~\ref{fig:perturbapp}). The nine realizations are treated as repeated measurements, both for screening features and, later, for measuring the reproducibility of the model output.

Within each outer training fold, we clean candidate features and fit principal component analysis (PCA) to the deep and tensor blocks. We compute the intraclass correlation coefficient, ICC(2,1), across the original images and eight perturbations \citep{koo2016icc}, and Spearman grade associations across all testable cleaned/PCA-transformed candidates. Benjamini--Hochberg false discovery rate (FDR) correction applies to that full test family \citep{benjamini1995fdr}; its survivors are intersected with features meeting ICC$\ge0.60$. After removing redundant features at $|\rho|>0.95$, we apply patient-bootstrap Elastic-Net stability selection at every candidate count \citep{zou2005elasticnet,meinshausen2010stability}. We retain up to 120 automatically selected features, then add any available prespecified clinical descriptors missing from this set. These additions can bypass the automatic criteria. Across folds, the combined set contained 108--126 features before context variables were constructed.

Context variables are the mean raw feature values at the same patient's other lumbar levels, for retained clinical and radiomic features. Context construction precedes training-fold-fitted Rank-Gauss and $z$-score normalization \citep{beasley2009rankgauss}, giving 202--237 inputs. Routine cleaning uses training medians. If residual missing values remain, including in raw columns added back after screening, the released reader fills them using full-table medians. Context copies account for $41\%$ of attribution mass (Section~\ref{sec:interp}); Appendix~\ref{app:screen} details the selection stages.

\subsection{Interpretable additive ordinal model}
\label{sec:model}
The score is additive across features and segments,
\begin{equation}
s_{i,\ell}=w_{\ell,0}+\sum_{j} w_{\ell,j}\,f_j(x_{i,\ell,j})
        =w_{\ell,0}+\sum_j g_{\ell,j}(x_{i,\ell,j}),
\label{eq:additive}
\end{equation}
where $f_j$ is a learned one-dimensional shape function, $w_{\ell,j}$ a segment weight, and $g_{\ell,j}=w_{\ell,j}f_j$ the segment-weighted contribution. Eq.~\eqref{eq:additive} defines global importance as $\mathbb{E}|g_{\ell,j}|$ and decomposes each score into an intercept and per-feature contributions evaluated from the shape functions. The decomposition is exact in $s$; the reported score $\hat y^{\mathrm{cont}}=1+\sum_k\sigma(\alpha(s-\theta_k))$ applies a fixed monotone link. Per-feature terms convert to grade units through this link (locally, $\partial\hat y^{\mathrm{cont}}/\partial g_{\ell,j}=\alpha\sum_k\sigma'(\alpha(s-\theta_k))$, one number shared by all features of a given disc). 

We instantiate $f_j$ with ProtoNAM \citep{xiong2024protonam}, whose prototype-based encoding and hierarchical shape learning stabilize training on tabular features, and train it under the CORAL loss (unweighted classes) with a hierarchical auxiliary term, an accuracy-surrogate term, and output, segment and task-smoothness regularizers. Six clinical descriptors (DHI, disc height, T2SI ratio and ROI intensity, ASI and its peak difference) carry a soft monotonicity penalty in the clinically expected direction; all remaining features are unconstrained. Segment weights let the same feature act differently across L3--L4, L4--L5 and L5--S1 without merging levels. Appendix~\ref{app:hparam} gives the loss terms, weights and search ranges.

Four tabular baselines were evaluated: an Explainable Boosting Machine (EBM) \citep{caruana2015intelligible}, Elastic Net with segment-by-feature interactions \citep{zou2005elasticnet}, sparse partial least squares discriminant analysis (sPLSDA) \citep{lecao2011splsda}, and XGBoost \citep{chen2016xgboost}. Each pipeline used patient-grouped five-fold evaluation and a common feature-screening design. Fold assignments and retained predictors were model-specific unless explicitly matched. The released EBM screen uses ICC$\ge0.75$, compared with $0.60$ in the other four pipelines. Model-specific selection and decoding are detailed in Appendix~\ref{app:hparam}. CORN \citep{shi2021corn} and cross-entropy were not used because neither exposes a single score to serve as the axis.

\subsection{Evaluation and model selection}
\label{sec:evaluation}

Patients were grouped across discs. ProtoNAM was optimized on the training patients. At each epoch, loss and accuracy were evaluated on the outer validation patients. Validation loss controlled early stopping, and validation accuracy selected the checkpoint subsequently evaluated on those same patients. Predictions were collected from all five outer folds. ProtoNAM uses shuffled stratified group folds; the released EBM, Elastic Net and XGBoost pipelines use GroupKFold, and sPLSDA uses a group-balanced split with seeded tie-breaking. XGBoost also uses outer validation labels to select its iteration count. EBM's internal bagging and calibration, and Elastic Net's and sPLSDA's tuning, instead operate within the outer training data.

Pooled out-of-fold point estimates are accompanied by patient-level cluster-bootstrap $95\%$ confidence intervals ($1{,}000$ resamples), retaining all discs of a sampled patient \citep{bland2007repeated,efron1979bootstrap}. Matched ablations use paired resamples. The original analysis used split seed 0 and training seed 1. A separate five-run summary comprises a rerun with these seeds and four additional partition/seed pairs; paired ablations use the matched rerun. Main-table CORAL grades use the probability rule $\hat p_k>0.5$. Separate threshold-diagnostic scripts refit probability decision thresholds using labelled fold outputs, including same-fold and pooled-output analyses; these are separate from main-table predictions.

We report ordinal agreement (accuracy, MAE, off-by-one accuracy Acc$\pm$1, balanced accuracy, quadratic-weighted $\kappa$ \citep{cohen1968weighted}) and continuous agreement (Spearman $\rho$, Lin's concordance correlation coefficient (CCC) \citep{lin1989ccc}, Bland--Altman bias and limits \citep{bland1986agreement}); Appendix~\ref{app:metrics} defines each. ProtoNAM screening thresholds (ICC $\ge0.6$, FDR $0.05$, redundancy $0.95$, automatic-set cap $M{=}120$) are fixed across folds; all hyperparameters, the values searched and the computing environment are listed in Appendix~\ref{app:hparam}.

A large language model assisted with LaTeX preparation, language editing and code--result cross-checking. The original figure artwork is retained, except for the explicitly documented reconstruction of the absolute grade-error distribution. The authors take responsibility for the reported results.

\section{Results}

\subsection{Model comparison and feature-category ablation}
Table~\ref{tab:main}(a) reports the original five-model results. ProtoNAM yielded MAE $0.226$, quadratic-weighted kappa (QWK) $0.873$ $[0.854,0.890]$, accuracy $0.806$ $[0.788,0.825]$ and Acc$\pm$1 $0.971$. EBM yielded QWK $0.867$ and CCC $0.885$, compared with ProtoNAM's CCC $0.875$. XGBoost yielded Spearman $0.876$, QWK $0.737$ and CCC $0.662$. Table~\ref{tab:baselines} lists published image-model results and their evaluation settings.

For the feature-category ablation in Table~\ref{tab:main}(b), CCC was $0.875$, $0.871$, $0.819$ and $0.741$ for all categories, clinical/classic plus radiomics, deep plus tensor, and clinical/classic alone, respectively. The full input set yielded accuracy $0.806$, compared with $0.776$ for clinical/classic plus radiomics.

\label{sec:repeats}
The original analysis yielded accuracy $0.806$. The five-run summary ($0.793\pm0.005$) comprised a rerun on the original partition and four additional partitions; it does not include the original $0.806$ run. Mean MAE was $0.240\pm0.005$, QWK $0.870\pm0.001$, balanced accuracy $0.776\pm0.009$, Spearman $0.888\pm0.001$ and CCC $0.876\pm0.001$ (mean $\pm$ SD; Table~\ref{tab:repeats}). The five repeat accuracies ranged from $0.789$ to $0.803$. Paired ablations used the matched rerun (accuracy $0.792$).

\begin{table}[t]
\centering
\small
\setlength{\tabcolsep}{4pt}
\begin{tabular}{lccccccc}
\toprule
 & MAE & QWK & Sp. & BAcc & CCC & Acc & Acc$\pm$1 \\
\midrule
\multicolumn{8}{l}{\emph{(a) Five models, full multi-category features}}\\
ProtoNAM & \textbf{.226} & \textbf{.873} & .888 & \textbf{.774} & .875 & \textbf{.806} & .971 \\
EBM & .239 & .867 & \textbf{.889} & .727 & \textbf{.885} & .787 & .977 \\
Elastic Net & .256 & .857 & .884 & .681 & .872 & .767 & .981 \\
XGBoost & .409 & .737 & .876 & .413 & .662 & .609 & \textbf{.983} \\
sPLSDA & .479 & .744 & .819 & .644 & .760 & .621 & .921 \\
\emph{ProtoNAM, 5 repeats} & \emph{.240} & \emph{.870} & \emph{.888} & \emph{.776} & \emph{.876} & \emph{.793} & \emph{.970} \\
\midrule
\multicolumn{8}{l}{\emph{(b) ProtoNAM, feature-set ablation}}\\
Full multi-category & .226 & .873 & .888 & .774 & .875 & .806 & .971 \\
Classic+Radiomics & .259 & .858 & .885 & .754 & .871 & .776 & .969 \\
Deep+Tensor & .333 & .813 & .850 & .639 & .819 & .704 & .967 \\
Classic only & .410 & .751 & .795 & .557 & .741 & .642 & .953 \\
\bottomrule
\end{tabular}
\caption{Model comparison and feature-category ablation. (a) Original model-specific patient-grouped five-fold evaluations, followed by means of five additional ProtoNAM runs; (b) ProtoNAM feature subsets on the original partition. Sp.: Spearman; BAcc: balanced accuracy. Bold indicates the best value among the five original models in panel (a), with lower MAE and higher values for the other metrics preferred}
\label{tab:main}
\end{table}

\subsection{Ordinal and continuous agreement}
\begin{figure}[t]
\centering
\begin{minipage}{0.95\columnwidth}
\centering
\setlength{\unitlength}{\linewidth}
\begin{picture}(1,0.045)
\put(0.23604,0.008){\makebox(0,0)[b]{\small\rmfamily (a) Normalized confusion}}
\put(0.75185,0.008){\makebox(0,0)[b]{\small\rmfamily (b) Grade-error distribution}}
\end{picture}\par\nointerlineskip
\includegraphics[width=\linewidth]{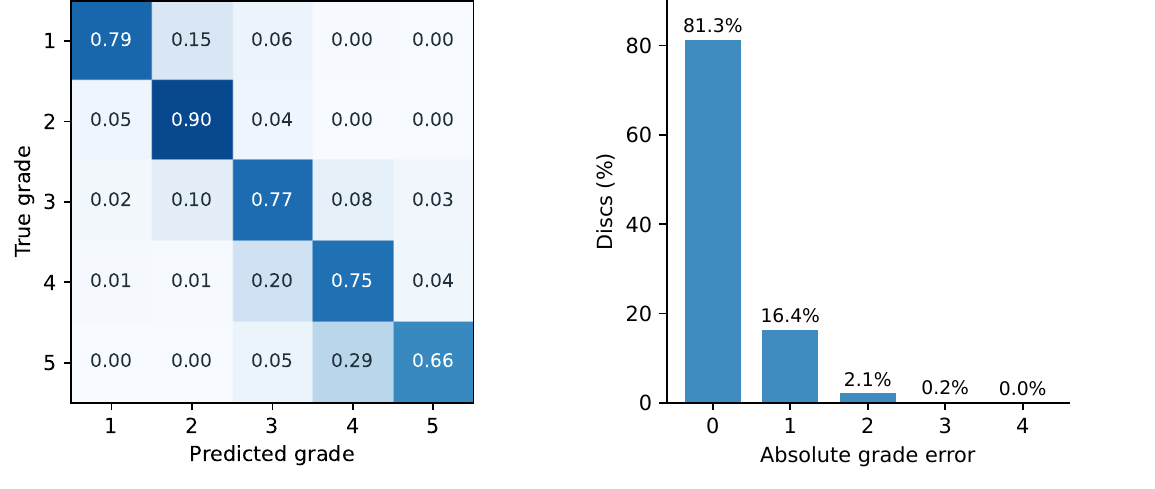}
\end{minipage}
\caption{Discrete agreement over $2{,}322$ discs: (a) displayed row-normalized confusion matrix, with rows denoting reference grades and columns predicted grades; (b) approximate absolute grade-error distribution. Percentages were reconstructed from the displayed row-normalized confusion matrix and the reference-grade counts}
\label{fig:confusion}
\end{figure}

\begin{figure}[t]
	\centering
	\begin{minipage}[c]{0.46\textwidth}
		\centering
		\includegraphics[width=\linewidth]{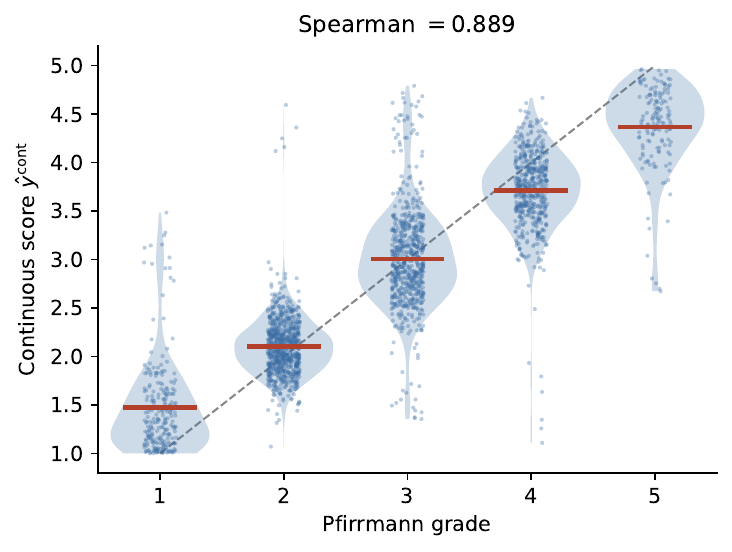}
	\end{minipage}%
	\hfill
	\begin{minipage}[c]{0.50\textwidth}
		\centering
		\scriptsize
		\setlength{\tabcolsep}{1.5pt}
		\begin{tabular}{llcc}
			\toprule
			Method (year) & Data & Acc & QWK/$\kappa$ \\
			\midrule
			\multicolumn{4}{l}{\emph{SPIDER (public)}}\\
			Ours (OOF) & SPIDER & .726 & .786 \\
			Patil et al.\ (2026) & SPIDER & .603 & --- \\
			\multicolumn{4}{l}{\emph{Mendeley (public)}}\\
			Ours (OOF) & Mendeley & .867 & .912 \\
			Natalia et al.\ (2024) & Mendeley & .881 & --- \\
			SpineScan (2025) & Mend.$+$pr. & .78--.82 & --- \\
			\multicolumn{4}{l}{\emph{Other}}\\
			Ours (OOF) & In-house & .613 & .554 \\
			Ours (pooled) & 3 sources & .806 & .873 \\
			McSweeney et al.\ (2025) & NFBC (pr.) & .767$^{\ast}$ & .70 \\
			\bottomrule
		\end{tabular}
	\end{minipage}

	\vspace{1.5ex}

	\captionof{figure}{Continuous score against Pfirrmann grade in pooled out-of-fold predictions. Violins show per-grade distributions and red bars their means}
	\label{fig:scatter}

	\captionof{table}{Per-source positioning. ``Ours'' rows are out-of-fold results of models trained on mixed sources on each source's held-out discs; baseline rows are as reported by their authors under their own splits, MRI protocols, inclusion criteria and label sets. Patil et al.\ use a multiparametric SPIDER test set and Natalia et al.\ a different Mendeley-derived release. $^{\ast}$Balanced accuracy on a different cohort; pr.: private}
	\label{tab:baselines}
\end{figure}

The analyses in this and the following subsections use the out-of-fold predictions of the main run (original partition) unless stated otherwise. Figure~\ref{fig:confusion}(b) reconstructs the absolute-error distribution from the displayed row-normalized matrix and the reference-grade counts: approximately $81.3\%$, $16.4\%$, $2.1\%$, $0.2\%$ and $0.0\%$ have errors of 0--4 grades, respectively. Per-grade recall is $0.79/0.90/0.77/0.75/0.66$ for I--V; grade~V has the lowest recall and contains $179$ discs, whereas grade~I is the least frequent class ($163$ discs). The continuous score correlated with the reference grade (Spearman $0.888$, CCC $0.875$; Fig.~\ref{fig:scatter}) and varied within each grade (within-grade SD $0.31$--$0.53$). Scores were compressed at the extremes (mean score $1.48$ at grade~I and $4.37$ at grade~V). Bland--Altman analysis gives a disc-level bias of $-0.019$ with limits of agreement $[-1.010,0.972]$, tightening to $[-0.702,0.664]$ (CCC $0.921$) when a patient's three segments are averaged (Fig.~\ref{fig:baapp}); per-segment metrics are in Table~\ref{tab:segment}.

Boundary distance was examined as a retrospective error-ranking signal. The distance of $\hat y^{\mathrm{cont}}$ from the nearest decision boundary discriminated correct from incorrect grades with area under the receiver operating characteristic curve (AUROC) $0.650$; abstaining on the closest $20\%$ raises accuracy from $0.806$ to $0.839$ (MAE $0.226\!\to\!0.187$), and at $50\%$ coverage retained-disc accuracy reaches $0.881$. The model's maximum class posterior is a weaker signal (AUROC $0.529$; accuracy $0.827$ at $80\%$ coverage, decreasing below $60\%$ coverage).

\subsection{Per-source positioning}
Table~\ref{tab:baselines} reports out-of-fold agreement for L3--S1 on each source and published results on related public data. SPIDER accuracy was $0.726$ $[0.689,0.764]$; Patil et al.~\citep{patil2026spider} report a test accuracy of $0.603$ using 218 patients, multiparametric MRI, a patient-level 60/20/20 split and 315 test discs. Accuracy on our Mendeley subset was $0.867$ $[0.850,0.885]$; Natalia et al.~\citep{natalia2024} report a mean accuracy of $0.881$ using 515 studies, a single-radiologist label set, predicted disc height plus colour correlograms, and 10-fold cross-validation on their dataset version. On the in-house cohort, which has no published comparator, accuracy was $0.613$ $[0.537,0.679]$ (QWK $0.554$); this cohort contains predominantly advanced degeneration ($172$ of its $240$ discs are grade IV or V), comes from a scanner mix disjoint from the public sets and contributes $80$ patients. McSweeney et al.~\citep{mcsweeney2025robust} report a balanced accuracy of $0.767$ on another cohort; our pooled balanced accuracy was $0.774$.

\subsection{Reliability and ablations}
\label{sec:abl}
In a representative fold, cleaning reduced $6{,}907$ candidates to $6{,}501$; after PCA of the deep and tensor blocks, redundancy removal reduced the ICC$\cap$FDR intersection to $586$ features and automatic selection plus available prespecified clinical descriptors yielded $108$--$126$ features per fold (plus their context copies, Section~\ref{sec:screen}). $103$ features were selected in at least three of five folds and $74$ in at least four.

In the original run (accuracy $0.806$), we re-extracted all four feature categories under each of the nine conditions and re-scored every held-out disc with its own fold's model. Continuous-score reliability was ICC(2,1) $=0.949$ $[0.943,0.955]$, with a mean $|\Delta\hat y^{\mathrm{cont}}|$ of $0.232$ grade units. Decoded-grade reliability was ICC $=0.902$ $[0.893,0.910]$: a single perturbation changed the reported grade for $23.4\%$ of discs, and at least one of the eight did so for $57.6\%$; erosion combined with rigid motion had the largest effect and dilation the smallest (Table~\ref{tab:perturbbreak}).

With a paired patient-level cluster bootstrap on identical folds, the paired accuracy and QWK differences between screening variants had intervals spanning zero (no screen minus screen: $\Delta$Acc $+0.009$ $[-0.006,+0.023]$, $\Delta$QWK $+0.004$ $[-0.003,+0.011]$; Table~\ref{tab:ablation}), and output ICC was similar ($0.951$, $0.952$ and $0.952$ for no screening, ICC-only and ICC$+$FDR). Screening lowered the fraction of discs whose grade changes under at least one perturbation from $59.5\%$ to $54.8\%$ and the mean drift from $0.240$ to $0.224$. These comparisons use the matched rerun, whose output ICC is $0.952$ and mean drift $0.224$.

Internal--external evaluation, training on two sources and evaluating on the third, yielded pooled accuracy $0.519$ before target adaptation (Table~\ref{tab:transfer}). Refitting decision cutpoints on $m{=}20$ labelled target patients, with the learned score fixed, changed accuracy from $0.281$ to $0.378$ on SPIDER, $0.604$ to $0.674$ on Mendeley, and $0.554$ to $0.505$ on the hospital cohort. Refitting on all target labels yielded $0.382$, $0.709$ and $0.525$, respectively. The SPIDER source-level analysis covers $573$ discs; the separate third-party comparison uses $255$ matched discs (Appendix~\ref{app:rerun}).

We replaced CORAL with a scalar output trained by mean squared error and decoded by clip-and-round, keeping the backbone, segment weights, regularizers, monotonicity penalty, folds and selected features unchanged. This yielded aggregate differences ($\Delta$Acc $+0.004$ $[-0.011,+0.019]$, $\Delta$QWK $+0.001$, $\Delta$CCC $-0.003$, all intervals spanning zero) and reduced balanced accuracy from $0.770$ to $0.717$ ($+0.052$ $[+0.033,+0.073]$ in favour of CORAL). Recall fell from $0.798$ to $0.639$ on grade~I and from $0.685$ to $0.503$ on grade~V, while recall for grades II--IV increased slightly. There were no rank-consistency violations among $2{,}322$ discs with the ordinal head.

About half of the model inputs are within-patient context copies, accounting for $41\%$ of the attribution mass. Retraining without them on identical folds and features lowered accuracy by $3.2$ points (from $0.792$ to $0.759$ in the matched run; paired bootstrap $[+1.5,+5.1]$), with QWK $-0.019$ and CCC $-0.020$ (all intervals excluding zero); removing them only at test time reduced accuracy by $10.7$ points.

\begin{table}[t]
\centering
\small
\setlength{\tabcolsep}{4pt}
\begin{tabular}{lccccc}
\toprule
Variant & Acc & QWK & ICC$_{\hat y}$ & $|\Delta\hat y|$ & flip \\
\midrule
\multicolumn{6}{l}{\emph{(a) Reliability screening (identical folds, paired)}}\\
None (no ICC/FDR) & .800 & .874 & .951 & .240 & .595 \\
ICC only & .801 & .876 & .952 & .221 & .578 \\
ICC$+$FDR (ours) & .792 & .870 & .952 & .224 & .548 \\
\multicolumn{6}{l}{\footnotesize$\Delta$Acc(None$-$ours) $=+.009\,[-.006,.023]$; ICC CIs overlap}\\
\midrule

\bottomrule
\end{tabular}
\caption{Paired reliability-screening ablations. ICC$_{\hat y}$ is output ICC(2,1) across the original plus eight perturbed conditions; $|\Delta\hat y|$ is mean absolute continuous-score drift; flip is the fraction of discs whose grade changes under at least one perturbation. The difference interval uses a paired patient bootstrap. The matched ICC$+$FDR rerun retained a different number of features in one fold and yielded accuracy $0.792$, compared with $0.806$ in the original run}
\label{tab:ablation}
\end{table}

\begin{table}[t]
\centering\small
\begin{tabular}{lccc}
\toprule
Held-out source & Before target & 20-patient & All-target-label\\
 & adaptation & cutpoint refit & cutpoint refit\\
\midrule
SPIDER & .281 & .378 & .382\\
Mendeley & .604 & .674 & .709\\
Hospital & .554 & .505 & .525\\
\bottomrule
\end{tabular}
\caption{Accuracy in source-held-out evaluation and target adaptation. Cutpoint refitting uses target labels while the learned score remains fixed. The all-target-label column reports a cutpoint-refitting diagnostic. Pooled accuracy before target adaptation is $0.519$}
\label{tab:transfer}
\end{table}

\subsection{Interpretability analysis}
\label{sec:interp}
\begin{figure}[t]
\centering
\includegraphics[width=0.305\columnwidth]{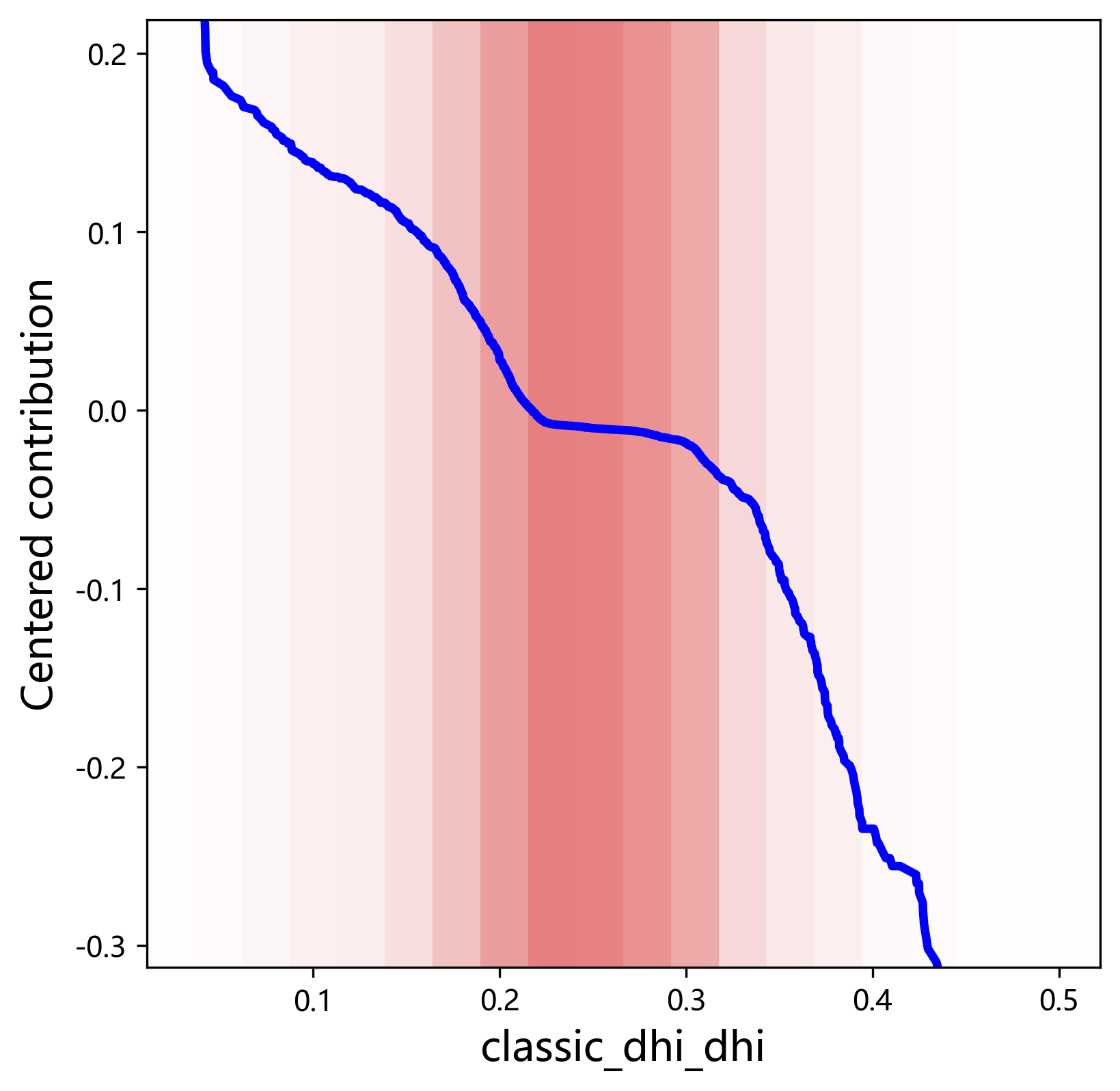}\hfill
\includegraphics[width=0.305\columnwidth]{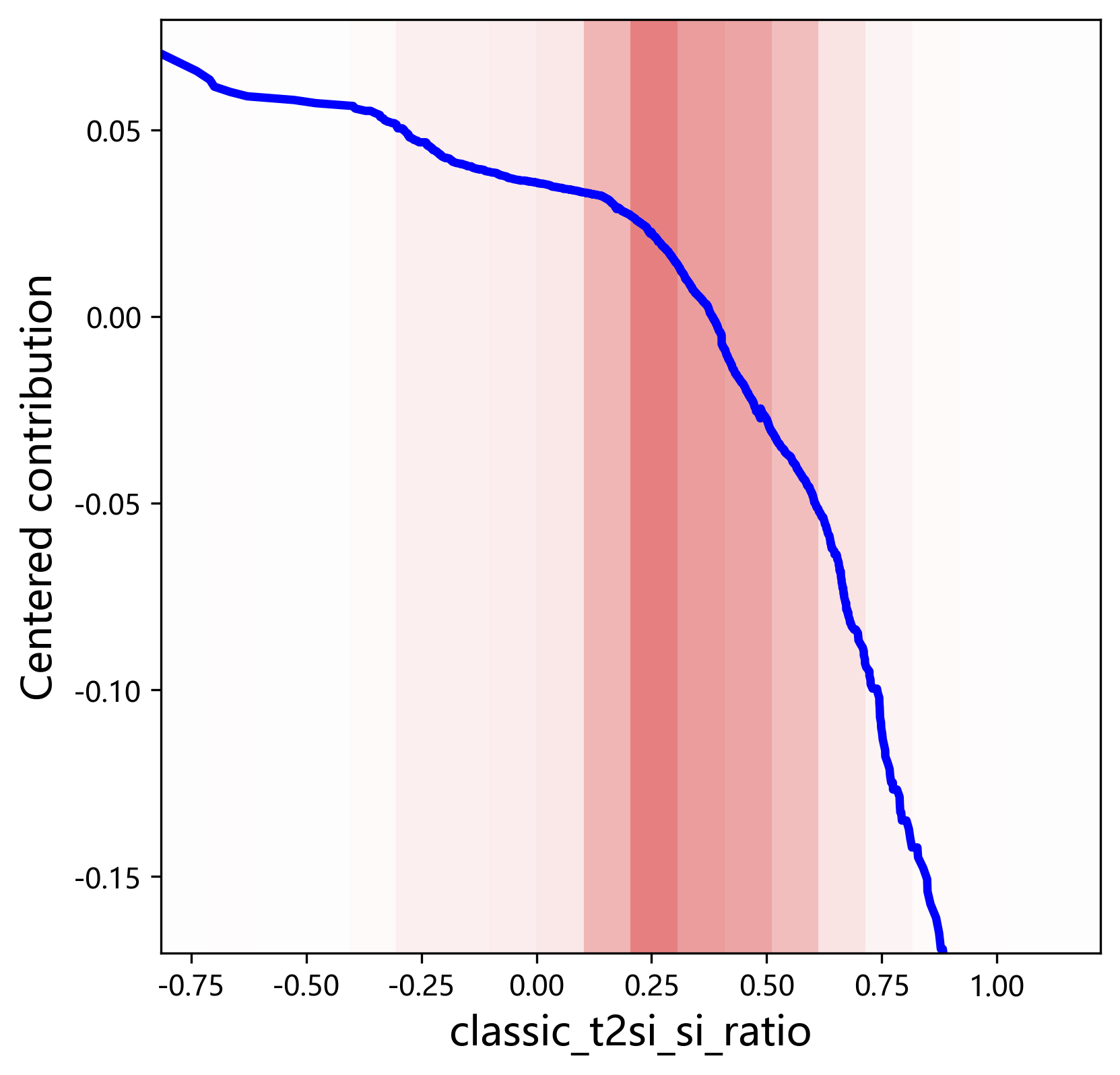}\hfill
\includegraphics[width=0.305\columnwidth]{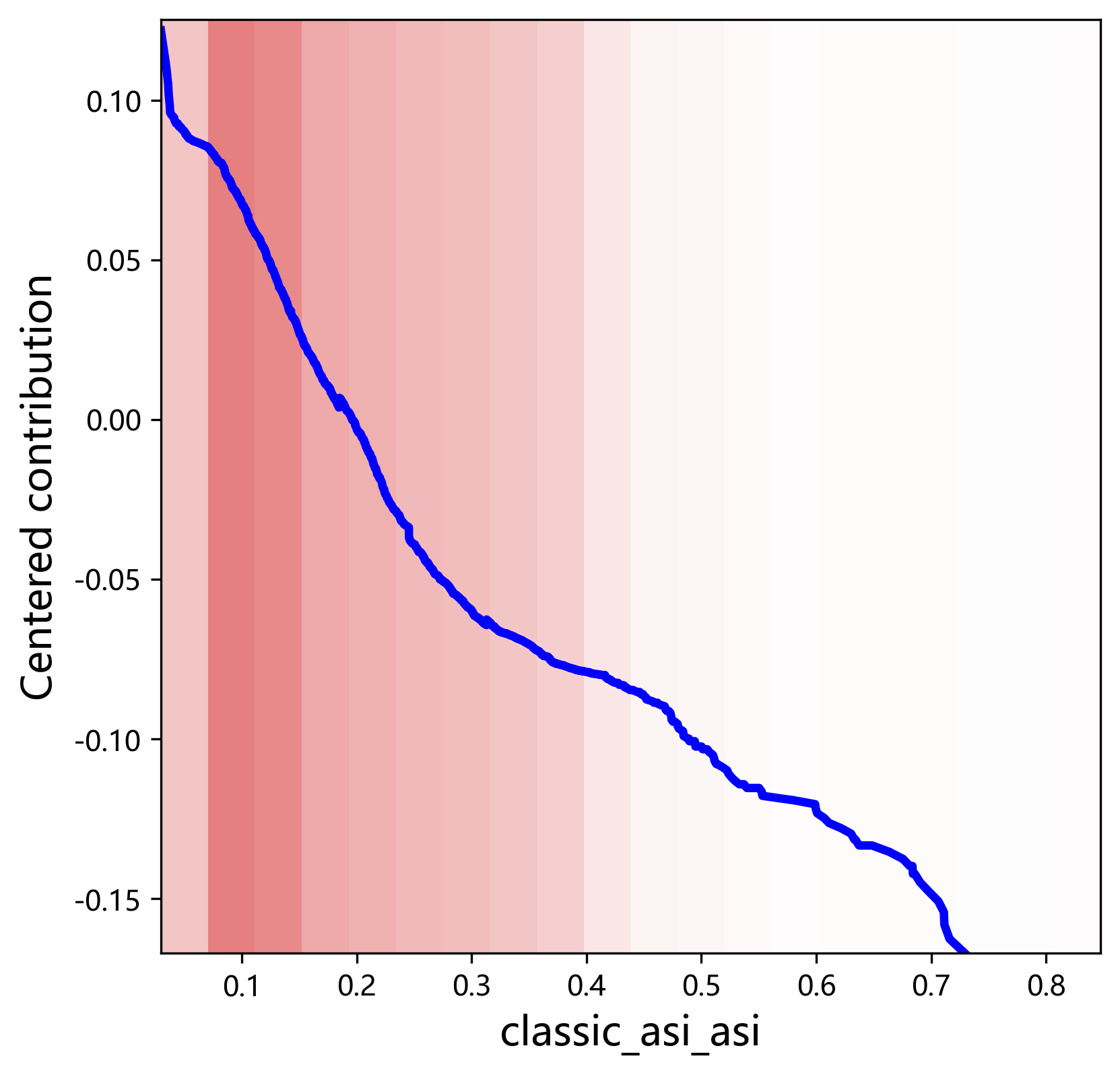}
\caption{Representative ProtoNAM clinical shape functions: disc-height index (left), T2 signal-intensity ratio (middle) and peak signal-intensity difference (right). All three carry a soft directional penalty; unconstrained radiomic and deep shape functions are shown in Fig.~\ref{fig:shape2}}
\label{fig:shape}
\end{figure}

Global importance, measured by mean absolute additive contribution (Fig.~\ref{fig:importance}), was distributed across feature categories. Radiomic components ranked highest; deep, classic and tensor features also appeared among the leading contributors. The clinical shape functions show the slopes and ranges over which the six directionally penalized descriptors discriminate grades (Fig.~\ref{fig:shape}; Section~\ref{sec:model}). Radiomic and deep components were unconstrained. Illustrative curves agreed most closely over densely sampled ranges (Fig.~\ref{fig:stabapp}).

\begin{figure}[t]
\centering
\includegraphics[width=0.82\columnwidth]{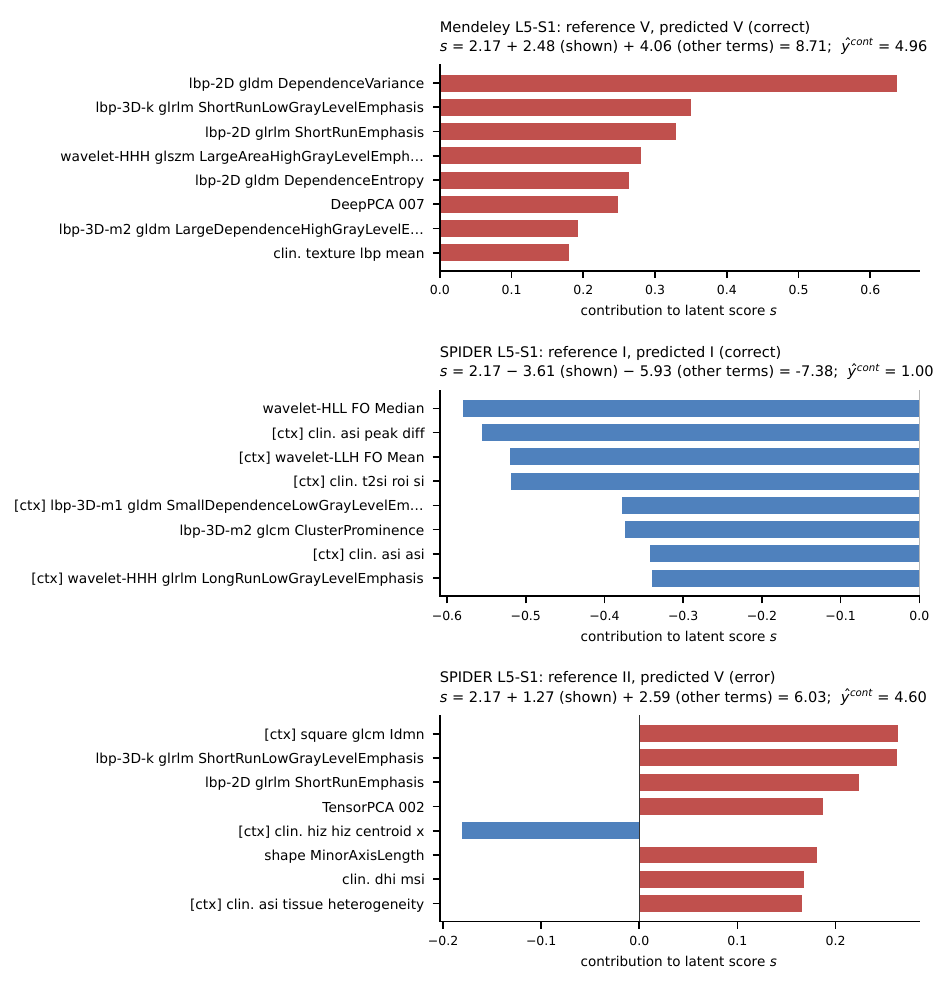}
\caption{Additive decomposition of the latent score for three L5--S1 discs from the original run: the eight largest terms per disc (red/positive: raise the score; blue/negative: lower it). [ctx] marks within-patient context copies. Each panel title gives the intercept, the sum of the terms shown, the sum of all other terms, the resulting latent score $s$ and the continuous score $\hat y^{\mathrm{cont}}$}
\label{fig:cases}
\end{figure}

Fig.~\ref{fig:cases} shows the additive decomposition for three L5--S1 discs. In a grade-V Mendeley disc, LBP-filtered radiomic texture terms raised the score. In a grade-I SPIDER disc, the largest negative terms included context copies of the clinical ASI peak difference and T2SI. For the third disc, graded II and predicted V, texture, tensor and disc-height terms raised the score. The eight largest terms accounted for 33--38\% of the deviation from the intercept in each case. Within-patient context copies accounted for $41\%$ of the overall attribution mass.

\section{Discussion}
The additive ProtoNAM model with a rank-consistent CORAL head produced a continuous expected Pfirrmann grade. Across 774 cases (2{,}322 discs), the five-run summary yielded MAE $0.240\pm0.005$, QWK $0.870\pm0.001$, Spearman $0.888\pm0.001$, balanced accuracy $0.776\pm0.009$ and CCC $0.876\pm0.001$. In the original run, the continuous score was more stable under controlled perturbations than its decoded grade (ICC $0.949$ vs.\ $0.902$).

\subsection{Clinical relevance and potential use}
\paragraph{Within-grade variation}
Pfirrmann grades group images with heterogeneous appearances \citep{murto2023reliability,griffith2007modified}. The continuous score separates discs within each reference grade (within-grade SD $0.31$--$0.53$), allowing those model-defined differences to be inspected.

\paragraph{Perturbation stability}
Under the controlled perturbations, one perturbation changed the decoded grade for $23.4\%$ of discs, while mean continuous-score drift was $0.232$ grade units. Averaging three lumbar levels gave CCC $0.921$ against the patient's mean reference grade.

\paragraph{Selective review}
In retrospective selective prediction, accuracy among retained discs was $0.839$ at approximately $80\%$ coverage in the original run, compared with $0.806$ without abstention; it reached $0.881$ at $50\%$ coverage. Boundary distance discriminated correct from incorrect grades with an AUROC of $0.650$.

\paragraph{Evidence a radiologist can check}
Each latent score decomposes into contributions from disc height, T2 signal and texture features. These contributions let a reader compare the measurements driving the score with the image. The selection record identifies automatically screened features and prespecified clinical additions. Context contributions show how the patient's other lumbar levels, available on a standard sagittal examination, affect the score.

\subsection{Methodological implications}
The additive model links an expected grade to explicit feature contributions. The matched regression-head ablation reduced recall at grades I and V, consistent with regression toward the more prevalent middle grades. Controlled perturbations affected continuous scores and decoded grades differently: small score changes can cross a decision boundary and change the discrete grade. Screening reduced grade changes under perturbation while output ICC remained similar. Shape functions describe the model's learned associations in latent-score space \citep{lundberg2017shap,yip2016radiomics}.

\subsection{Limitations}
The pooled analysis combines three data sources, with Mendeley contributing most patients; source-held-out evaluation measures transfer within these sources. Differences in reference grading, case mix and acquisition could each contribute to the transfer gap. Without a common blinded rereading, their contributions cannot be separated, including in the released-grader comparison.

All $774$ cases were retrospective. The expected score is supervised by Pfirrmann grades and has no independent within-grade, biomechanical, hydration or pain reference. Controlled perturbations measure sensitivity to specified image changes; repeat-scan cohorts are needed to establish test--retest reliability, and longitudinal cohorts to assess sensitivity to biological change.

Automatic segmentations were not compared with expert contours. Soft directional penalties do not enforce strict monotonicity, and identically numbered PCA components from different folds need not represent the same anatomical attribute. These properties limit physiological interpretation of the feature curves. Context variables require other lumbar levels, and the study uses sagittal T2 images only, without sex- or age-stratified performance analysis.

Selective prediction was a retrospective simulation with limited error-ranking discrimination. No reader-time, referral-outcome or benefit--harm measurements were collected. Prospective studies with independent clinical outcomes are needed to evaluate research stratification and determine whether score-guided review improves clinical decisions.

\section{Conclusions}
An additive ordinal model maps single-sequence MRI features to a continuous expected Pfirrmann grade with traceable latent-score contributions. In this retrospective cohort of $774$ patients and $2{,}322$ discs, the five-run summary yielded MAE $0.240$, QWK $0.870$ and CCC $0.876$. The continuous score was more stable than its decoded grade under eight controlled perturbations in the original run. Source-held-out grading agreement declined, and cutpoint refitting had different effects across sources.

\section*{Acknowledgements}
We thank the physicians of Shanghai Ninth People's Hospital, Shanghai Jiao Tong University School of Medicine, for guidance on the clinical aspects of this study.

\section*{Compliance with Ethical Standards}
\subsection*{Ethics approval}
The study used retrospective, de-identified imaging. The Ethics Committee of Shanghai Ninth People's Hospital, Shanghai Jiao Tong University School of Medicine approved the hospital study (SH9H-2026-T696-1) and waived informed consent because of its retrospective design and anonymized data. Direct identifiers were removed and study identifiers assigned before analysis under institutional data-security procedures. The originating SPIDER study received approval from Radboud University Medical Center (IRB 2016--2275) with informed consent waived for retrospective, de-identified research \citep{vandergraaf2024spider}; this is the original study's approval. Public-dataset licensing is distinct from research consent.
\subsection*{Consent to participate}
Informed consent for the hospital study was waived as described above. SPIDER's original study reported a waiver. Mendeley was used as a publicly released dataset; its reuse licence does not itself establish a consent waiver for this analysis.
\subsection*{Consent to publish}
The illustrated images are presented without direct patient identifiers. The hospital participation-consent waiver and public-data licences do not by themselves establish consent to publish identifiable material. Publication permissions are addressed separately in the editor-facing declaration form.

\subsection*{Funding}
This work was supported by the Fudan Undergraduate Research Opportunities Program (Grant No. S26124-1).

\subsection*{Author contributions}
\textbf{Shichen Shangguan:} Conceptualization, Methodology, Software, Validation, Formal analysis, Investigation, Writing -- original draft, Writing -- review \& editing, Visualization. \textbf{Junyi Hu:} Data curation, Methodology, Software, Validation, Writing -- review \& editing, Visualization. \textbf{Fuan Zhi:} Methodology, Software, Data curation, Writing -- original draft. \textbf{Jie Zhao:} Methodology, Supervision. \textbf{Han Qiao:} Data curation, Methodology, Supervision, Experiment guidelines. \textbf{Yimin Wei:} Methodology, Supervision, Investigation.

\subsection*{Competing interests}
The authors declare that they have no known competing financial interests or personal relationships that could have appeared to influence the work reported in this paper.

\subsection*{Data availability}
SPIDER \citep{vandergraaf2024spider} is available at \url{https://doi.org/10.5281/zenodo.10159290}; the Mendeley lumbar spine MRI dataset, version 2 \citep{sudirman2019mendeley}, is available at \url{https://doi.org/10.17632/k57fr854j2.2}. Both public releases use CC BY 4.0. The hospital imaging data cannot be shared publicly because of patient privacy, ethics and institutional data-use restrictions.

\subsection*{Code availability}
Analysis code is available at \url{https://github.com/SgSc733/ivd_degeneration_analysis.git}. The implementation includes feature processing, screening and model training; restricted imaging and hospital labels are excluded. Environment versions and seeds are listed in Appendix~\ref{app:hparam}.

\bibliographystyle{JIIM-numeric}
\bibliography{references}

\clearpage
\appendix

\counterwithin{equation}{section}

\section{Datasets}
\label{app:data}
SPIDER \citep{vandergraaf2024spider} is public under CC-BY 4.0; the Mendeley lumbar spine MRI dataset \citep{sudirman2019mendeley} is public under CC BY 4.0 (version 2), and we use the Pfirrmann annotations distributed with it. The in-house cohort is a retrospective, de-identified single-centre collection; it is not public and cannot be redistributed under the governing institutional agreement. This paper introduces no new public dataset.

\begin{figure}[H]
\centering
\includegraphics[width=0.80\columnwidth]{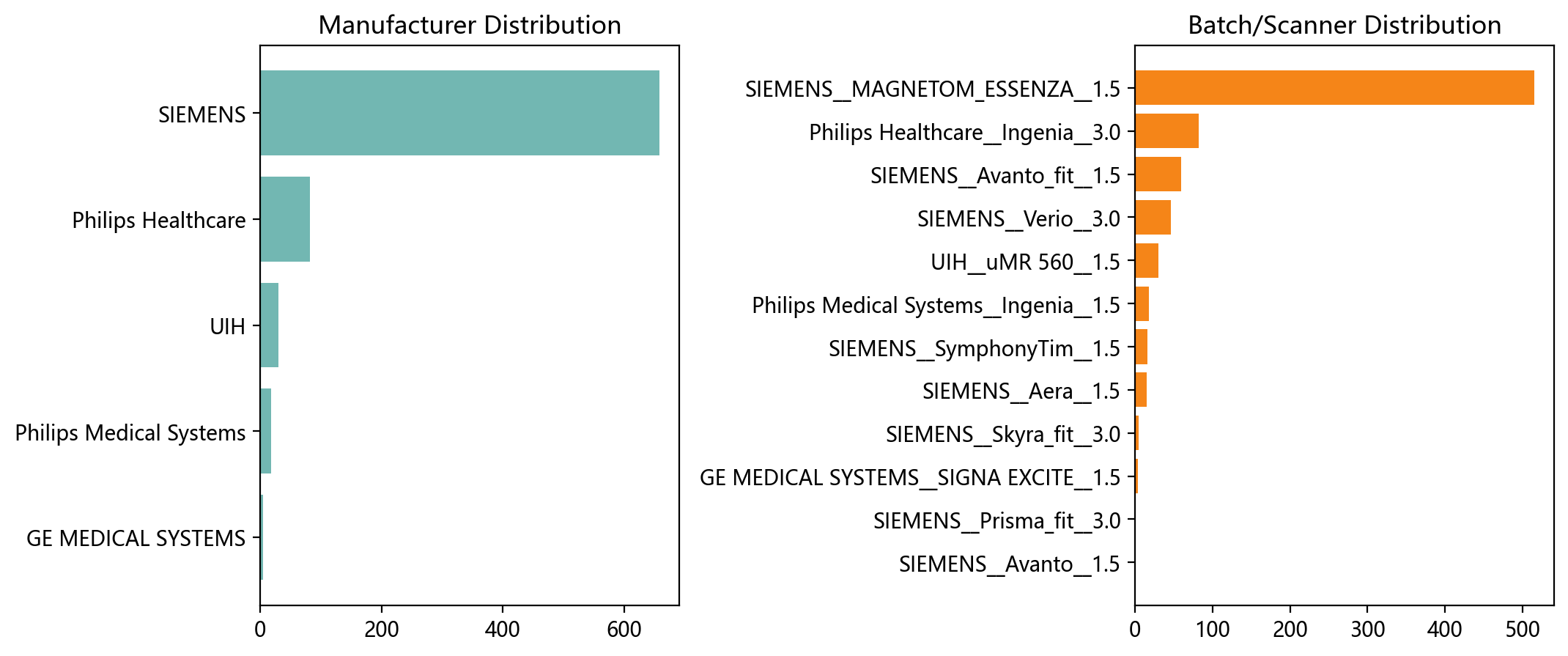}
\caption{Manufacturer and scanner distribution}
\label{fig:scanapp}
\end{figure}

The hospital cohort contributes $172$ of the $718$ grade-IV/V discs and a scanner mix disjoint from the public sets. The original source-level description reports $103$ grade-V discs across the two public cohorts. Cohort sizes and pooled grade counts are given in Section~\ref{sec:cohort}; Figure~\ref{fig:scanapp} preserves the original source-level distributions.

Pixel spacing spans $\sim$0.29--1.03\,mm, slice thickness $\sim$0.9--4.0\,mm, TR $\sim$1000--5570\,ms and TE $\sim$80--124\,ms across 1.5\,T and 3.0\,T systems from several vendors.

Of $827$ candidate cases, $53$ were excluded by the rule-based checks of Section~\ref{sec:roi} (empty or out-of-range masks, implausible centroids, missing neighbouring vertebrae, severe artefacts). Exclusions were applied before any modelling and independently of the label.

Fig.~\ref{fig:scanapp} summarizes manufacturer and scanner distributions. Reference-grade counts are reported in Section~\ref{sec:cohort}. The cohort mixes 1.5\,T and 3.0\,T systems from several vendors, and grades concentrate at II--IV.

\section{Segmentation, ROI and feature definitions}
\label{app:feat}
\subsection{Clinical and classic features}
\label{app:classic}
The classic block has $279$ candidate dimensions per disc and quantifies the geometric, signal and texture characteristics used in Pfirrmann grading. The disc-height index (DHI) and disc-width ratio (DWR) are
\begin{equation}
\mathrm{DHI}=\frac{2\,\mathrm{H}_{\mathrm{disc}}}{\mathrm{H}_{\mathrm{up}}+\mathrm{H}_{\mathrm{low}}},\qquad
\mathrm{DWR}=\frac{\mathrm{H}_{\mathrm{disc}}}{\mathrm{W}^{\mathrm{big}}_{\mathrm{disc}}},
\end{equation}
where $\mathrm{W}^{\mathrm{big}}_{\mathrm{disc}}$ is the mask width along the disc midline. For L5--S1, whose vertebral geometry is asymmetric, the implementation uses $\mathrm{DHI}_{\mathrm{L5-S1}}=\mathrm{H}_{\mathrm{disc}}/\mathrm{H}_{\mathrm{up}}$. Fitting a two-component Gaussian mixture (100 iterations, 10 initializations, seed 42) to the disc intensity histogram gives nucleus and annulus peaks $\mathrm{SI}_{\mathrm{NP}},\mathrm{SI}_{\mathrm{AF}}$, and
\begin{equation}
\mathrm{ASI}=\frac{|\mathrm{SI}_{\mathrm{NP}}-\mathrm{SI}_{\mathrm{AF}}|}{\mathrm{SI}_{\mathrm{CSF}}},\qquad
\mathrm{T2SI}=\frac{\mathrm{SI}_{\mathrm{NP}}}{\mathrm{SI}_{\mathrm{CSF}}},
\end{equation}
where the CSF reference is the mean above the canal ROI's 25th percentile (with a whole-image 95th-percentile fallback) and the nucleus signal is the mean of a connected bright-nucleus proxy (75th-percentile threshold, 3-by-3 elliptical opening, minimum area 20, minimum intensity coefficient of variation). ASI captures nucleus--annulus contrast and T2SI captures relative nucleus signal. The canal-stenosis ratio is
\begin{equation}
\mathrm{DSCR}=\left(1-\frac{d}{m}\right)\times100,
\end{equation}
where $d$ is the dural-sac diameter at the disc level and $m$ is the ideal canal diameter inferred from a quadratic, zero-smoothing spline through Shi--Tomasi posterior landmarks \citep{shi1994features,deboor2001splines}. DHI and DWR use the central ROI (ratio $0.8$) and equivalent heights from the disc and adjacent-vertebra masks.

The remaining classic dimensions comprise box-counting fractal dimension after 512-by-512 normalization, Otsu thresholding with a 65th-percentile fallback, Canny thresholds 30/100 and a sparse-edge morphology fallback \citep{ma2020fractal}; Gabor responses at wavelengths $\{2,4,6,8,10\}$ and eight orientations (22.5-degree spacing, $\gamma=0.5$, $\sigma=0.56\lambda$) summarized by mean, standard deviation, energy, entropy and skewness \citep{gabor1946}; seven Hu invariant moments plus log moments and shape summaries \citep{hu1962}; uniform LBP with $P=8,R=1$ (10-bin histogram, mean, standard deviation, entropy and energy) \citep{ojala2002lbp}; Sobel gradient magnitude and 36-bin orientation summaries; and Euclidean distance-transform and skeleton morphology \citep{canny1986edge} (mean, standard deviation, maximum thickness proxy, skeleton pixels, branches and endpoints). These descriptors are computed with fixed filter, binning and morphology settings across discs and perturbations.

\subsection{PyRadiomics, deep and tensor feature categories}
\label{app:learned}
The PyRadiomics block has $1{,}688$ dimensions. Using the PyRadiomics library with IBSI-aligned definitions, we extract first-order, 3D-shape, GLCM, GLRLM, GLSZM, GLDM and NGTDM families from the original image and eight fixed filter-derived images (Laplacian-of-Gaussian, wavelet, square, square-root, logarithm, exponential, gradient and LBP-derived images). The configuration uses a fixed grey-level bin width of $16$ and distance $1$, applied identically across folds and perturbations.

\begin{figure}[t]
\centering
\includegraphics[width=0.9\columnwidth]{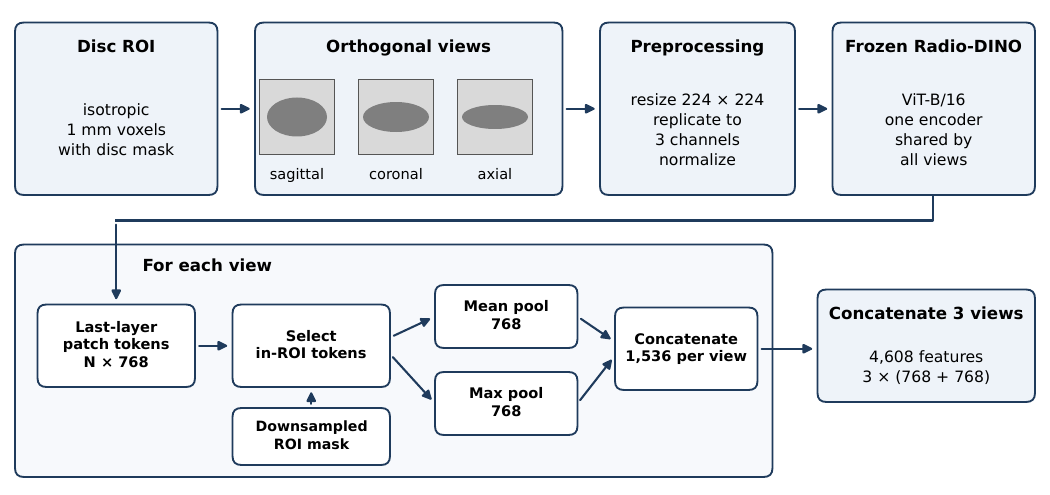}
\caption{Deep-feature extraction workflow. The isotropic disc ROI is rendered into sagittal, coronal and axial views, resized and channel-replicated, and passed through a frozen Radio-DINO ViT-B/16 encoder. The downsampled ROI mask selects patch tokens; mean and maximum pooling produce 768 values each per view, and concatenating the three views yields the 4{,}608-dimensional deep representation}
\label{fig:deepapp}
\end{figure}

The deep block has $4{,}608$ dimensions. The view encoder follows the vision-transformer and self-supervised DINO design \citep{dosovitskiy2021vit,caron2021dino}, and the frozen medical-imaging backbone limits end-to-end degrees of freedom. Each isotropic disc ROI is rendered in sagittal, coronal and axial views, resized to $224\times224$, replicated to three channels and normalized for the frozen Radio-DINO ViT (Snarcy/RadioDino-b16). Last-layer patch tokens are mean- and max-pooled under the downsampled in-ROI mask, yielding $1{,}536$ values per view and $3\times1{,}536=4{,}608$ after concatenation (Fig.~\ref{fig:deepapp}).

The tensor block has $332$ dimensions. Every disc is resampled to $1\,\mathrm{mm}^3$ and cropped or padded to a common $(Z,Y,X)=(72,40,64)$ ROI. For Tucker/HOSVD, masked intensities are clipped to the 1st--99th percentiles and standardized; each mode is decomposed by SVD, retaining the smallest rank at $95\%$ squared-singular-value energy (spectral summaries capped at $K=10$). We summarize singular values and energy fractions, multilinear ranks, truncated-core energy distributions and relative reconstruction error. For the non-local low-rank patch branch (NLRTA-LSR), whose reconstruction uses the alternating-direction method of multipliers \citep{boyd2011admm}, raw $4\times4\times4$ patches are grouped with $n=64$ nearest neighbours in a $15^3$ search window (at most 64 groups); noise is $0.3\times1.4826\times\mathrm{MAD}$ of the background, followed by two outer feedback iterations and 50 ADMM iterations with equal mode weights, $\alpha=0.1$, $\rho=1.05$ and $\varepsilon=10^{-16}$. We retain reconstruction-error, first-10 singular-spectrum, inverse-singular-value, log-sum and effective-rank means and standard deviations. For the CP branch, rank-$8$ ALS (maximum 1,000 iterations, tolerance $10^{-4}$) yields component weights and energy fractions, effective rank, and entropy/Gini concentration of factor vectors for the three leading components, together with reconstruction error. These statistics describe spatial-mode energy, non-local self-similarity and cross-mode co-variation. Only the deep and tensor blocks are PCA-compressed (training-fold fit, $95\%$ variance with a cap of $50$ components where applicable); classic and PyRadiomics dimensions enter screening in their original representation.

\section{Perturbations and fold-internal screening}
\label{app:screen}
Cleaning and deep/tensor PCA are fitted on outer training patients. ICC(2,1) is calculated across all nine image conditions, giving $\mathcal S_{\mathrm{rob}}=\{j:\mathrm{ICC}_j\ge0.60\}$. Spearman tests against reference grade and Benjamini--Hochberg correction use all testable cleaned/PCA candidates, giving $\mathcal S_{\mathrm{rel}}=\{j:q_j<0.05\}$. Their intersection is de-correlated: for pairs with $|\rho_{jk}|>0.95$, the feature with smaller $|\rho_j|\mathrm{ICC}_j$ is removed. Enabled patient-bootstrap stability selection uses $B=50$, Elastic-Net $\ell_1$ ratio $0.8$, an inner patient-grouped choice of $\lambda$, and frequency $\pi_j\ge0.30$, whether or not the candidate count exceeds 120. Only the automatic set is capped: $|\mathcal S_{\mathrm{auto}}|\le120$. Available prespecified clinical descriptors missing from this set are added, yielding $\mathcal S_{\mathrm{final}}=\mathcal S_{\mathrm{auto}}\cup C_{\mathrm{available}}$. The released configuration specifies up to eight such columns; they may bypass cleaning, ICC, FDR, redundancy or stability-selection gates. The reported combined set has 108--126 features, with 94--111 context copies giving 202--237 model inputs.

\begin{figure}[H]
\centering
\includegraphics[width=0.55\columnwidth]{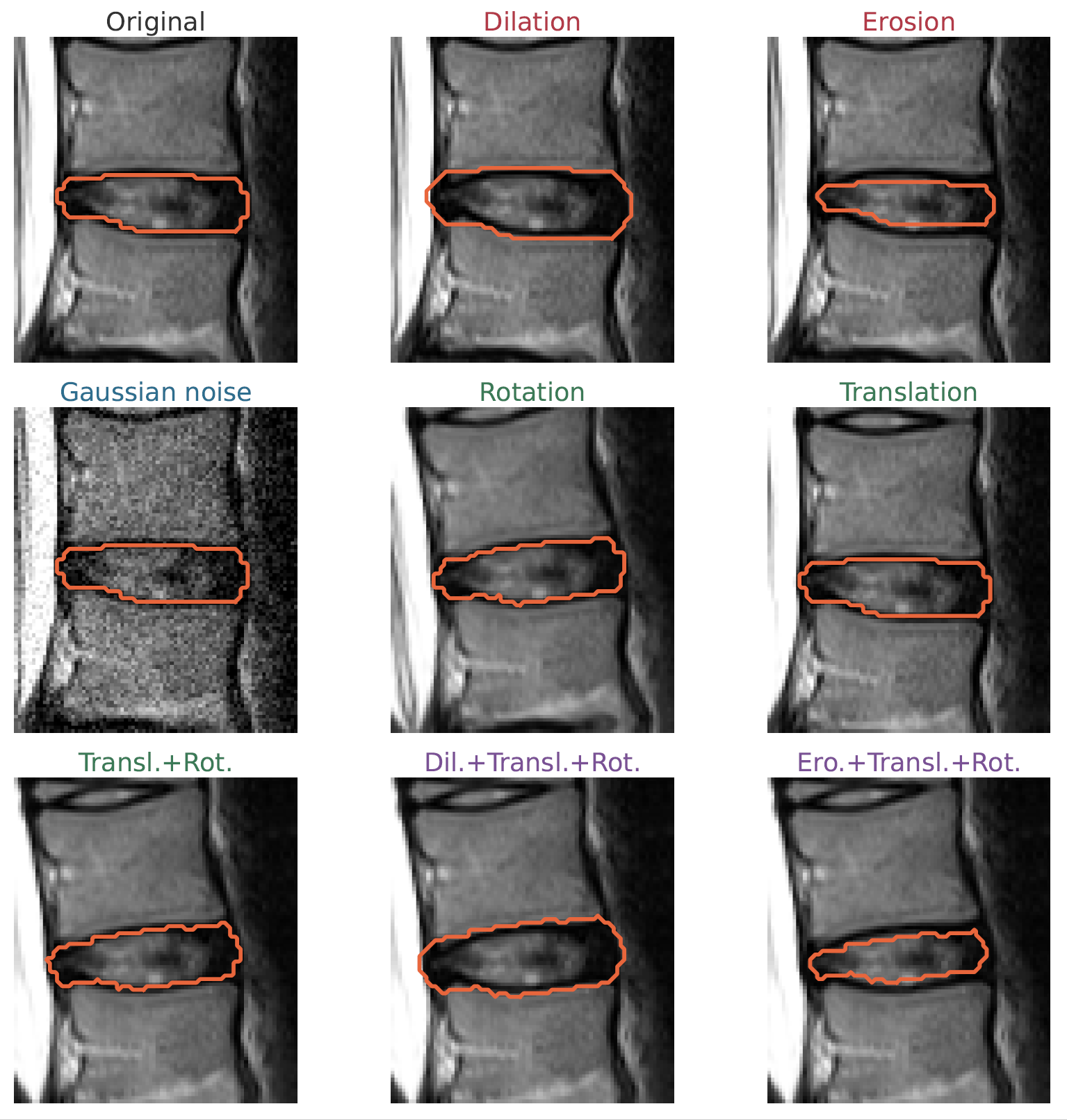}
\caption{The controlled-perturbation family $\mathcal{T}=\{T_r\}_{r=0}^{8}$ applied to one disc ROI, with the disc mask boundary in orange: mask operations (dilation, erosion), intensity (Gaussian noise), geometry (rotation, translation and their composition) and two triple compositions. Perturbation-ICC across these nine realizations is the feature-stability criterion used for screening}
\label{fig:perturbapp}
\end{figure}

The nine image conditions (original plus eight perturbations) are: original; morphological dilation; erosion; additive Gaussian noise; rotation; translation; translation$+$rotation; dilation$+$translation$+$rotation; and erosion$+$translation$+$rotation (Fig.~\ref{fig:perturbapp}). Mask operations perturb the boundary, rigid transforms are applied jointly to image and mask, and noise perturbs intensity to emulate SNR variation across scanners.

\begin{figure}[H]
\centering
\includegraphics[width=0.4\columnwidth]{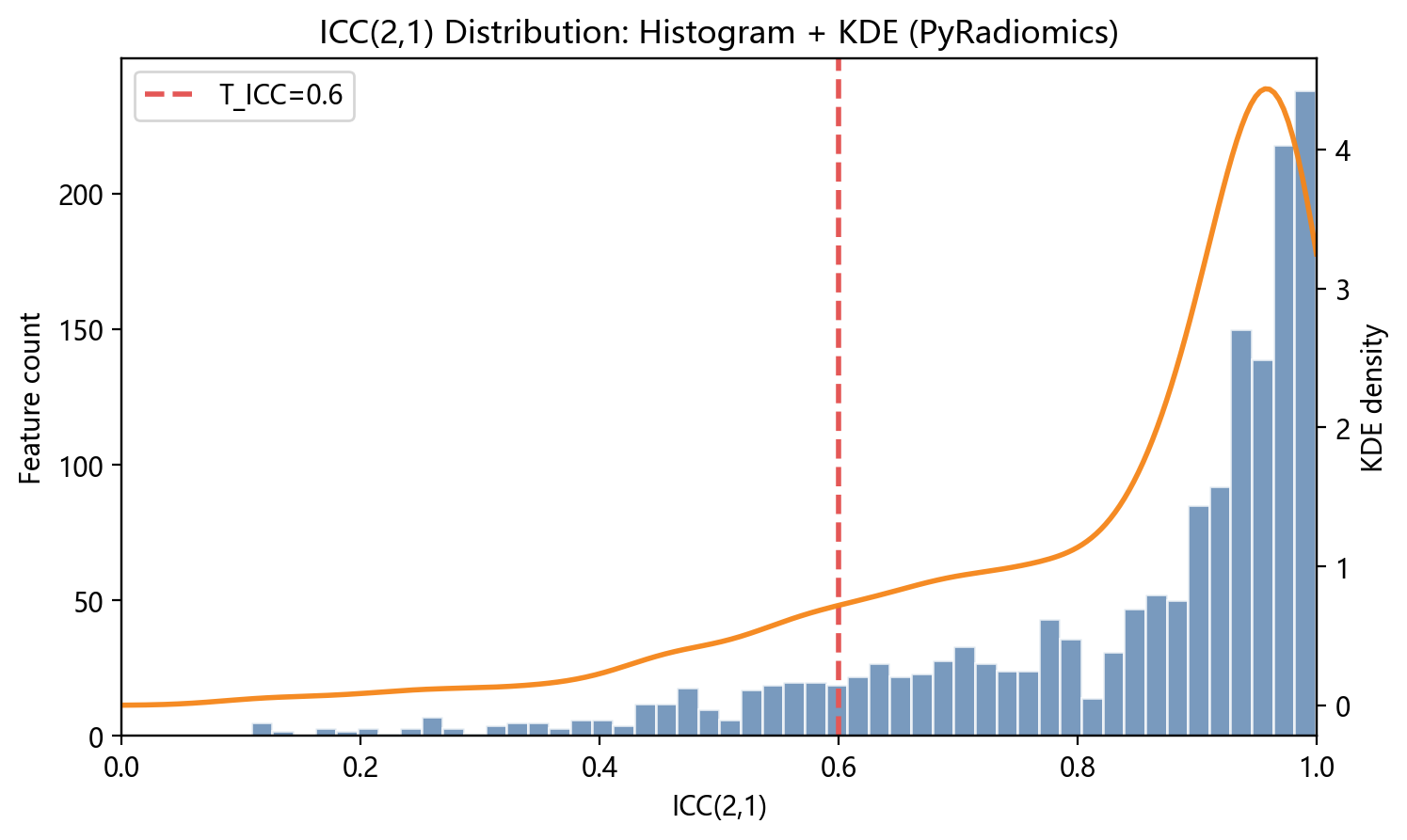}\quad
\includegraphics[width=0.4\columnwidth]{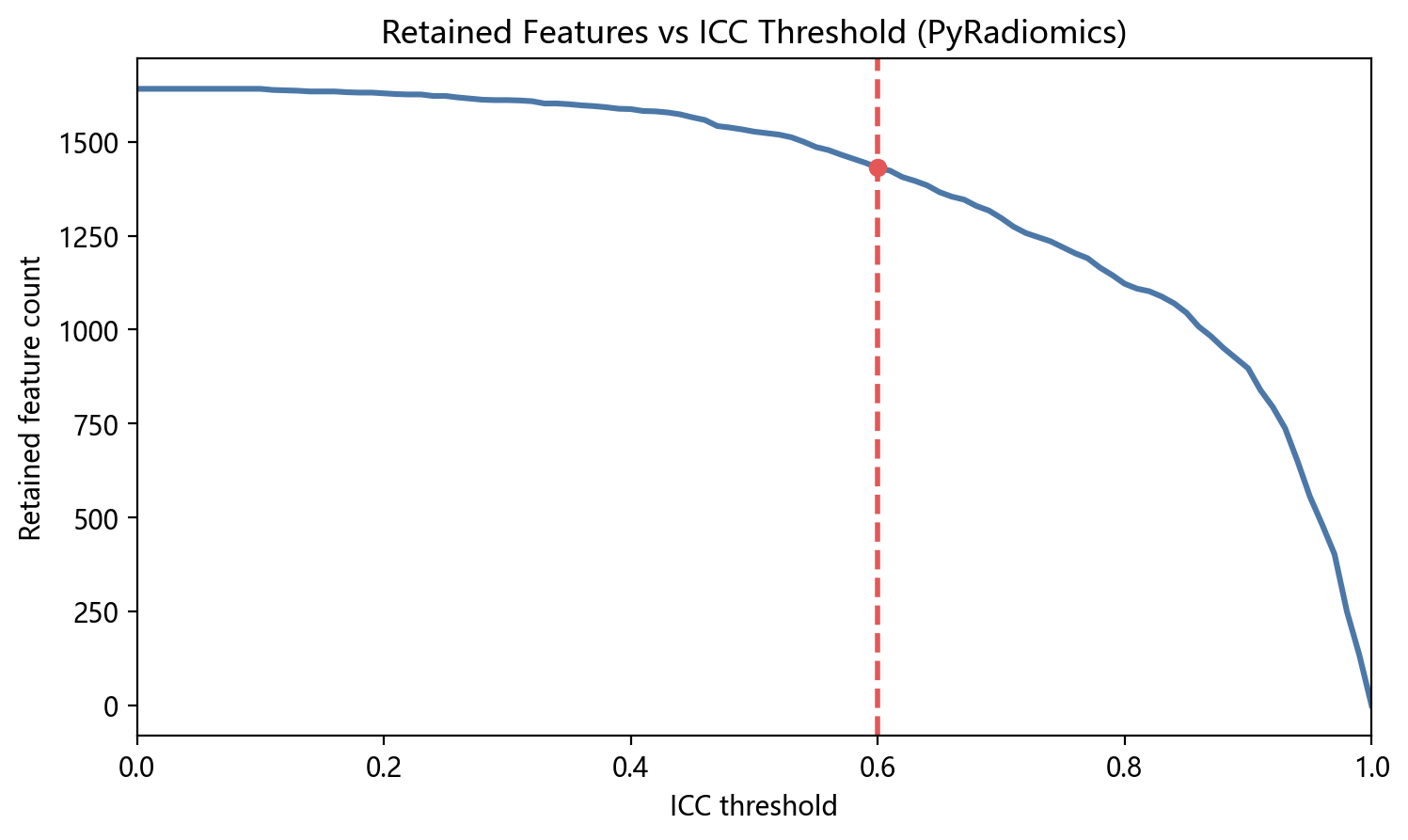}\\[2pt]
\includegraphics[width=0.4\columnwidth]{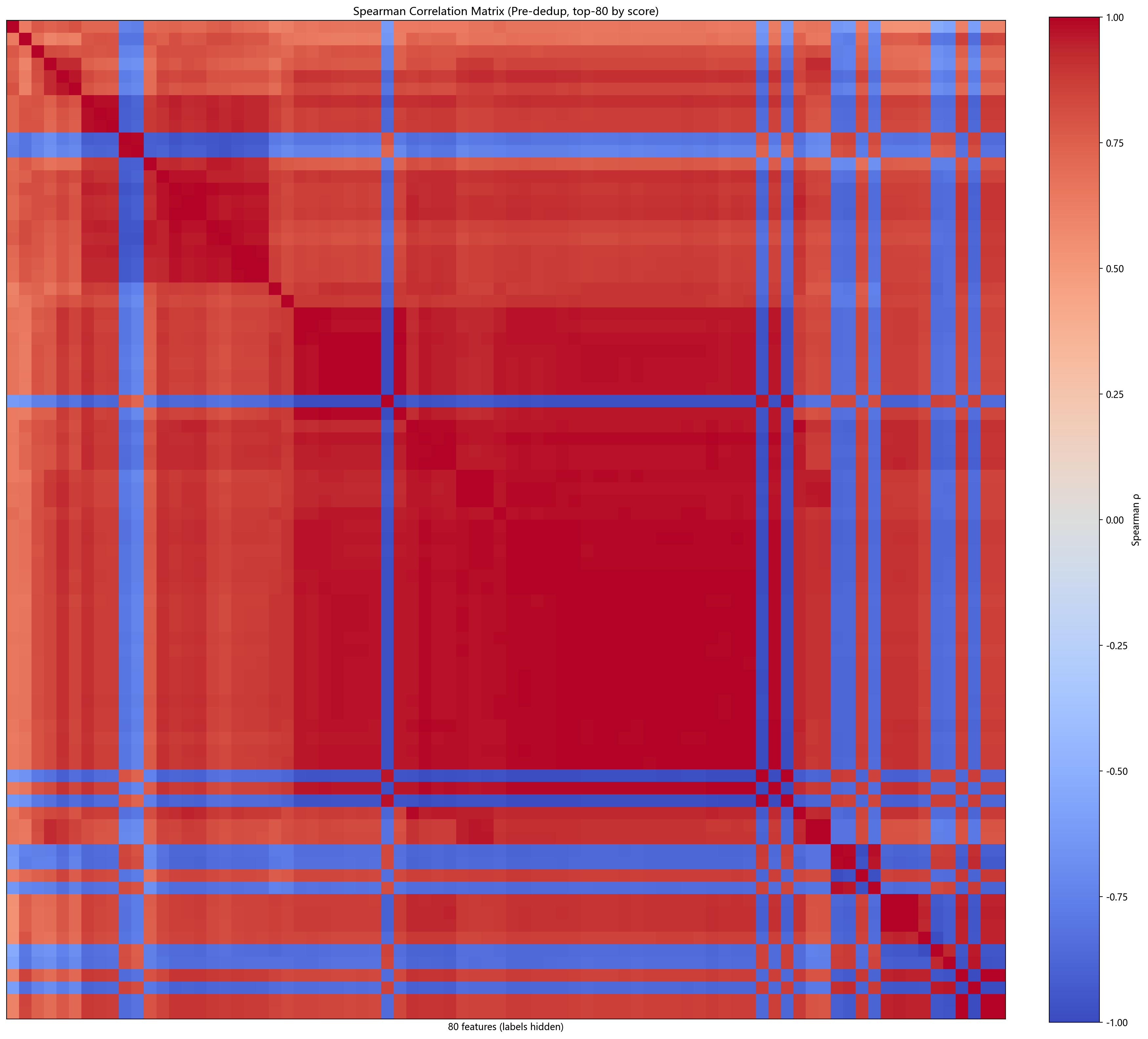}\quad
\includegraphics[width=0.4\columnwidth]{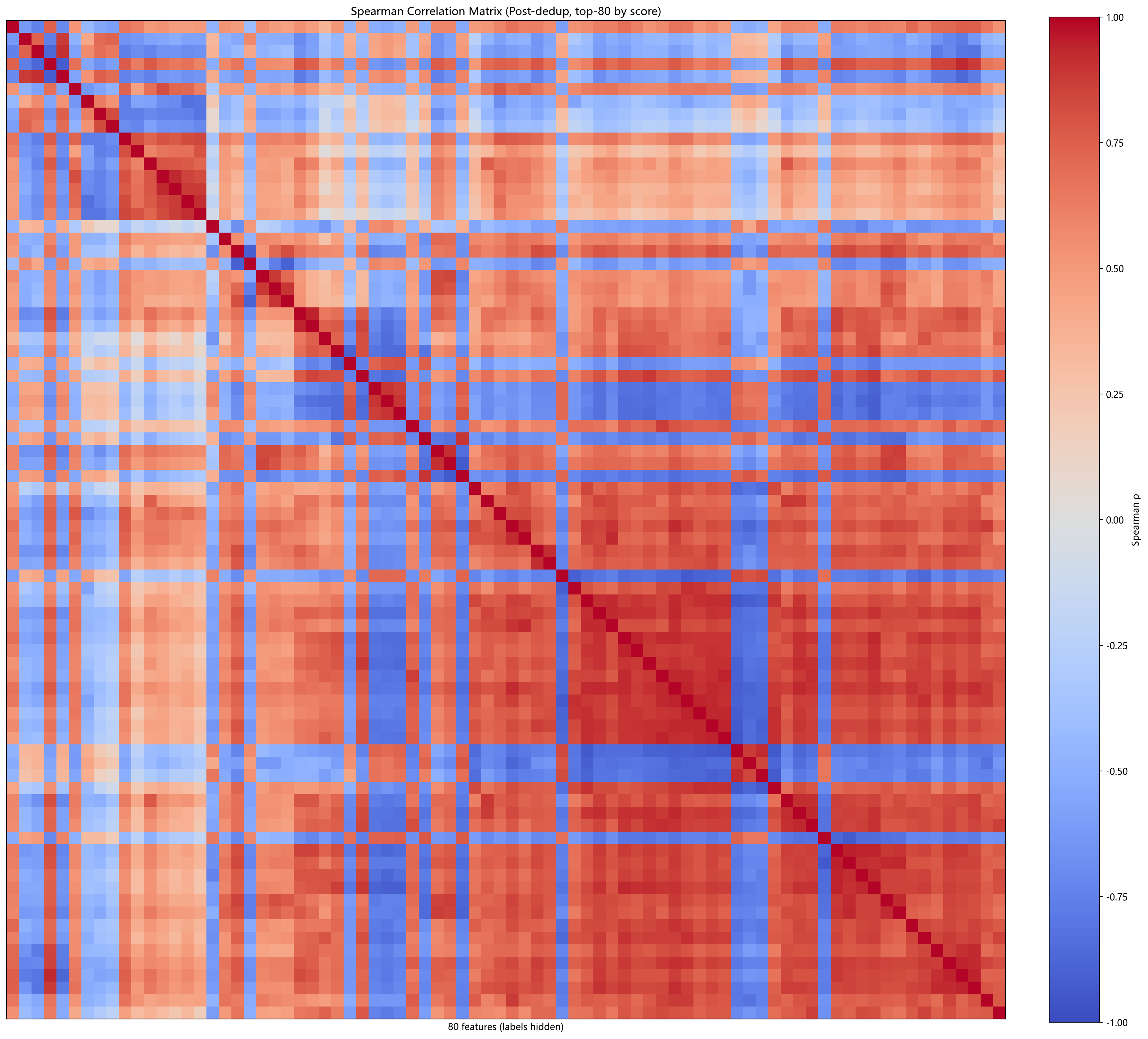}
\caption{Screening evidence. Top: radiomic ICC(2,1) distribution (left) and retained-feature count against ICC threshold (right). Bottom: Spearman correlation heatmaps of top features before (left) and after (right) redundancy removal}
\label{fig:iccapp}
\end{figure}

On one representative training fold of the full feature-category set, the funnel reads $6{,}907\to6{,}501$ (cleaning), PCA to $50$ (deep) and $16$ (tensor) components, ICC(2,1) filtering $1{,}815\to1{,}587$, Spearman$+$BH-FDR $1{,}815\to1{,}665$, their intersection de-correlated to $586$, and selection and clinical additions to $110$; across folds $108$--$126$ features are retained, becoming $202$--$237$ model inputs after context copies are appended (Table~\ref{tab:featurefunnel}). ICC(2,1) follows the two-way random, single-measure, absolute-agreement definition \citep{shrout1979icc}. Fig.~\ref{fig:iccapp} shows the right-skewed radiomic ICC distribution, how the retained count falls as the ICC threshold rises, and the correlation structure before and after redundancy removal. Algorithm~\ref{alg:pipeline} states the protocol compactly.

\begin{algorithm}[H]
	\caption{Fold-internal pipeline}
	\label{alg:pipeline}
	\raggedright
	\textbf{Input}: discs with labels $y$; patient groups; $5$ folds; original plus eight perturbed conditions $\mathcal{T}$\\
	\textbf{Output}: pooled out-of-fold $\hat y^{\mathrm{cont}},\hat y$ and their reliability under $\mathcal{T}$\\[2pt]
	\begin{algorithmic}[1]
		\STATE extract four-category features for every disc under all $9$ conditions (once, offline)
		\FOR{each fold $(\mathcal{D}_{\mathrm{tr}},\mathcal{D}_{\mathrm{va}})$ split by patient}
		\STATE clean; fit PCA on deep/tensor blocks using $\mathcal{D}_{\mathrm{tr}}$ only
		\STATE $\mathcal{S}_{\mathrm{rob}}\!\leftarrow\{j:\mathrm{ICC}(2,1)_j\ge0.6\}$ over $\mathcal{T}$ on $\mathcal{D}_{\mathrm{tr}}$
\STATE compute Spearman/BH over all cleaned/PCA candidates; intersect $\mathcal S_{\mathrm{rel}}$ with $\mathcal S_{\mathrm{rob}}$
\STATE remove redundant features; run enabled stability selection; cap $|\mathcal S_{\mathrm{auto}}|\le120$
\STATE add available prespecified clinical columns: $\mathcal S_{\mathrm{final}}=\mathcal S_{\mathrm{auto}}\cup C_{\mathrm{available}}$
\STATE construct within-patient context from raw selected values; fit normalization on $\mathcal D_{\mathrm{tr}}$
\STATE update backbone and CORAL cutpoints by gradient training on $\mathcal D_{\mathrm{tr}}$
\STATE use $\mathcal D_{\mathrm{va}}$ loss for early stopping and accuracy for checkpoint selection
\STATE reload selected checkpoint; score the same $\mathcal D_{\mathrm{va}}$ under all conditions; decode with $\hat p_k>0.5$
		\ENDFOR
		\STATE pool held-out predictions; patient-level cluster bootstrap for intervals
		\STATE \textbf{return} $\hat y^{\mathrm{cont}}$, $\hat y$, ICC$(2,1)$ of each across $\mathcal{T}$
	\end{algorithmic}
\end{algorithm}

\section{Re-running a released grader}
\label{app:rerun}
We evaluated the released model and weights of Minin et al.~\citep{minin2025spinescan} on reconstructed SPIDER volumes, using our reference labels. Of $100$ cases, $89$ yielded a complete five-disc reading and $85$ ($255$ discs at L3--S1) also belonged to our analysis set.

We reproduced the released inference procedure: each volume is reoriented to a canonical LPS frame using its direction cosines, the five mid-sagittal slices are taken, the authors' detection routine is called on each, slices in which all five lumbar discs are detected are kept, and the per-disc grade is the majority vote across them. Visual inspection confirmed that detections corresponded to the correct discs in superior-to-inferior order. McSweeney et al.~\citep{mcsweeney2025robust} released a feature-extraction pipeline without trained grading weights. Our sPLSDA baseline in Table~\ref{tab:main}(a) implements their method family (perturbation-ICC screening followed by sparse PLS) on the full cohort.

On the matched $85$ patients/$255$ L3--S1 discs, the released grader yielded accuracy $0.259$, QWK $0.291$, MAE $1.310$ and Spearman $0.486$. Mean predicted grade was $3.44$ versus reference mean $2.23$, an average overprediction of approximately $1.2$ grades; a diagnostic constant $-2$ shift yielded accuracy $0.404$. The authors reported accuracy $0.78$--$0.82$ on their own data. On this matched subset the original analysis reports $0.281$ for our SPIDER-held-out model and $0.729$ for our mixed-source model. The full SPIDER analysis instead covers $573$ discs and reports mixed-source accuracy $0.726$ (Table~\ref{tab:baselines}). The original matched-subset description reports $34.6\%$ grade-I discs.

\section{Evaluation metrics}
\label{app:metrics}
All primary metrics are computed on pooled disc-level out-of-fold predictions ($N=2{,}322$); patient-level aggregation is used only where stated. Let $y_n\in\{1,\ldots,K\}$ be the reference grade, $\hat y_n$ the decoded grade and $\hat y^{\mathrm{cont}}_n$ the continuous score.

Exact agreement, absolute ordinal error and agreement within one grade are
\begin{equation}
\mathrm{Acc}=\frac1N\sum_n\mathbf 1[\hat y_n=y_n],\quad
\mathrm{MAE}=\frac1N\sum_n|\hat y_n-y_n|,\quad
\mathrm{Acc}_{\pm1}=\frac1N\sum_n\mathbf 1[|\hat y_n-y_n|\le1].
\end{equation}

BAcc is the unweighted mean of the $K$ per-grade recalls, so each Pfirrmann grade contributes equally despite prevalence differences.

With confusion matrix $O$ and chance expectation $E$ from the marginals,
\begin{equation}
\kappa_Q=1-\frac{\sum_{a,b}w_{ab}O_{ab}}{\sum_{a,b}w_{ab}E_{ab}},\qquad w_{ab}=\frac{(a-b)^2}{(K-1)^2}.
\end{equation}

Let $r_n$ and $q_n$ be the ranks of $y_n$ and $\hat y^{\mathrm{cont}}_n$ (ties use average ranks). We report $\rho_S=\mathrm{corr}(r,q)$; for untied ranks,
\begin{equation}
\rho_S=1-\frac{6\sum_n(r_n-q_n)^2}{N(N^2-1)}.
\end{equation}

Lin's CCC measures correlation together with location and scale agreement,
\begin{equation}
\mathrm{CCC}=\frac{2\,\mathrm{cov}(\hat y^{\mathrm{cont}},y)}{\sigma^2_{\hat y^{\mathrm{cont}}}+\sigma^2_y+(\mu_{\hat y^{\mathrm{cont}}}-\mu_y)^2}.
\end{equation}

For $d_n=\hat y^{\mathrm{cont}}_n-y_n$, the bias is $\bar d$ and the 95\% limits of agreement are
\begin{equation}
\mathrm{LoA}_{\pm}=\bar d\pm1.96\,\mathrm{SD}(d).
\end{equation}

For $n$ subjects and $k$ repeated measurements, the two-way random, single-measure, absolute-agreement coefficient is
\begin{equation}
\mathrm{ICC}(2,1)=\frac{\mathrm{MS}_R-\mathrm{MS}_E}{\mathrm{MS}_R+(k-1)\mathrm{MS}_E+\frac{k}{n}(\mathrm{MS}_C-\mathrm{MS}_E)}.
\end{equation}
We apply it to feature values across the nine image conditions (original plus eight perturbations) during screening, and to $\hat y^{\mathrm{cont}}$ and decoded grades across the same conditions for output reliability.

For coverage $c$, retain the $\lfloor cN\rfloor$ discs with the largest distance of $\hat y^{\mathrm{cont}}$ from the nearest CORAL cutpoint mapped into expected-grade units and abstain on the remainder. Selective accuracy and MAE use the retained discs as the denominator; coverage is the retained fraction of the $2{,}322$ original-run discs.

\section{Hyperparameters, search and environment}
\label{app:hparam}
Table~\ref{tab:search} separates fixed settings, training-internal tuning and outer-label model-state selection. ProtoNAM's published configuration uses ICC$\ge0.60$, FDR $0.05$, redundancy $0.95$, stability frequency $0.30$ and an automatic-set cap of 120; EBM uses ICC$\ge0.75$. These fixed thresholds define the screening procedure \citep{koo2016icc,benjamini1995fdr,meinshausen2010stability}. ProtoNAM architecture and optimizer settings were fixed in the reported runs, while its epoch was selected using outer validation labels. Screening and head variants constitute the reported ablations.

Prototype encoding $p{=}1$, hidden width $32$, $6$ prototypes, $2$ shape layers, $1$ prediction layer, batch normalization on, dropout $0.25$ (hidden and output), temperature $\tau{=}16$, segment weights not shared across layers. Objective: CORAL loss with unweighted classes, hierarchical auxiliary weight $\beta{=}0.2$, accuracy-surrogate weight $0.1$, QWK-loss weight $0$, output regularizer $\lambda_{\mathrm{out}}{=}0.01$, segment regularizer $\lambda_{\mathrm{seg}}{=}0.01$, task smoothness $\lambda_{\mathrm{task}}{=}0.1$, soft monotonicity $\lambda_{\mathrm{mono}}{=}0.03$ on the six clinical descriptors listed in Section~\ref{sec:model} (quantile grid of $64$ points, applied to the task-weighted curve), weight decay $0.05$. Optimization: AdamW-style decay with a cosine schedule from $3\times10^{-4}$ to $0$, batch size $128$, at most $300$ epochs, early stopping on outer validation loss with patience $50$ and $\min\Delta=10^{-4}$, checkpoint selected on the same outer validation patients' accuracy; the selected epochs were $191$--$218$ across the five folds. Feature harmonization and pairwise interactions are available in the implementation but were disabled for every reported result.

Two ablations modify the model after feature selection: removing the within-patient context copies and replacing the ordinal head. Both use each fold's fitted selector from the matched ICC$+$FDR run, keeping folds and selected features identical across arms. The regress-then-round arm has no cumulative probabilities or CORAL cutpoints; its grade is $\mathrm{clip}(\mathrm{round}(s),1,K)$ and its axis the clipped score. All other settings are those listed above.

The released EBM configuration has 16 bags, validation fraction $0.15$, up to 128 bins, no interactions, maximum leaves 2, minimum samples 4 and early-stopping patience 200. Its CORAL calibrator uses fitted scores from the outer training data, with a random disc-level 20\% internal holdout and binary-cross-entropy early stopping. Both fits use outer training data. Summaries include all folds; the highest-kappa fold is recorded separately.

Elastic Net uses unpenalized segment effects and penalized segment-by-feature interactions. Inner GroupKFold with three splits selects seven $\ell_1$ ratios and a 60-point $\lambda$ path by decoded-grade MAE, then refits on the outer training set. Candidate features and the path upper bound come from the outer training fold; transformations are fitted within inner training subsets. Grades use boundaries 1.5, 2.5, 3.5 and 4.5.

When tuning is enabled, sPLSDA selects component count, keep-$X$ and distance-to-probability scaling through patient-grouped three-fold tuning on the outer-training-selected predictors, maximizing validation-disc-count-weighted $-\mathrm{MAE}+3\kappa+\rho_S$. The released configuration enables segment alignment and Mahalanobis distance. Nearest-centre assignment gives the discrete grade; transformed distances give class probabilities and their expected grade. With tuning disabled, fixed settings are used.

XGBoost uses regression trees and training-fitted CORAL cutpoints. The released implementation selects iteration count using outer regression MAE (patience 50), then compares up to 50 candidate iterations by outer decoded MAE after training-fitted CORAL calibration, breaking ties by CORAL loss and earlier iteration. Final cutpoints are fitted on training scores and labels; outer labels determine tree count. The released segment one-hot option is disabled by default; enabling it adds segment indicators. These implementation defaults are distinguished from the original reported result rows.

The original ProtoNAM run uses training seed 1 and split seed 0. Released feature-selection routines use their local default seed 0 when no seed is passed; the training seed does not initialize their bootstrap. Evaluation bootstrap seed is 0 with 1,000 resamples. The repeat summary includes split seeds 1--4/training seeds 2--5 and a rerun with the original seeds; the four additional partitions ran on Linux with PyTorch 2.7. Model-specific fold generators need not produce matching folds.

The experiments were executed under Windows 11 with Python 3.11 and PyTorch 2.10 (CUDA 12.6); other libraries include NumPy, scikit-learn, pandas, PyRadiomics and TotalSpineSeg.

The original experimental metrics were computed from the out-of-fold predictions saved by the training runs. The perturbation-reliability analysis re-scores the saved fold checkpoints and reproduces the stored unperturbed predictions exactly (correlation $1.00000$, identical per-fold accuracies). Figure~\ref{fig:confusion}(b) was reconstructed approximately from displayed matrix values and updated reference-grade counts.

\begin{table}[H]
\centering
\scriptsize
\setlength{\tabcolsep}{2pt}
\begin{tabular}{@{}p{0.16\linewidth}p{0.22\linewidth}p{0.25\linewidth}p{0.27\linewidth}@{}}
\toprule
Object & Parameter & Search or fixed setting & Selection / use \\
\midrule
Screening & ICC / FDR & ICC $\ge0.60$ (EBM: $0.75$); BH-FDR $<0.05$ & Outer training patients; BH over all testable cleaned/PCA columns \\
Screening & Redundancy / cap & $|\rho|>0.95$; $M=120$ & Cap applies only to automatic set; add available clinical columns \\
Screening & Stability selection & $B=50$, $\ell_1$ ratio $0.8$; $\lambda$ path & Inner patient-grouped CV; retain $\pi\ge0.30$ \\
\midrule
ProtoNAM & CORAL cutpoints $\theta_k$ & Fitted on training-fold scores; ordered by construction & Applied to held-out scores; main decode uses $\hat p_k>0.5$ \\
ProtoNAM & Probability cutoff & $0.25$--$0.75$, step $0.01$ (diagnostic) & Label-reusing fold/pooled diagnostics; separate from main table \\
ProtoNAM & Architecture / epoch & Fixed architecture; up to 300 epochs & Outer loss: early stop; outer accuracy: checkpoint choice \\
\midrule
Elastic Net & $\ell_1$ ratio / $\lambda$ & Ratio $.05,.1,.2,.3,.5,.7,.9$; 60-point path & Inner patient-grouped 3-fold CV, $\lambda_{\min}$ \\
\midrule
sPLSDA & $H$, keep-$X$, $\alpha$ & $H\in\{2,3\}$; keep-$X\in\{10,15,20,30,40,50\}$; $\alpha\in\{0.5,1,2,4\}$ & Inner 3-fold criterion $-\mathrm{MAE}+3\kappa+\rho_S$ \\
\midrule
EBM & Bags / calibration & 16 bags; 128 bins; internal validation & Training-internal; calibration holdout is disc-random \\
XGBoost & Tree count / calibration & Regression early stopping and CORAL candidate ranking & Outer labels select iteration; training labels fit cutpoints \\
\bottomrule
\end{tabular}
\caption{Parameter settings and selection mechanisms. Training-internal tuning and outer-validation model-state selection are distinguished. CORAL cutpoints are trainable parameters; $0.5$ is the main-table probability decoding rule. Threshold diagnostics are separate analyses}
\label{tab:search}
\end{table}

\begin{table}[H]
\centering
\small
\setlength{\tabcolsep}{3pt}
\begin{tabular}{@{}p{0.16\linewidth}p{0.10\linewidth}p{0.16\linewidth}p{0.18\linewidth}p{0.25\linewidth}@{}}
\toprule
Feature category & Candidate $d$ & PCA & Selected per fold & Model input / role \\
\midrule
Clinical/classic & 279 & None & Included in screened pool & Original semantic descriptors \\
PyRadiomics & 1{,}688 & None & Included in screened pool & Original semantic descriptors \\
Deep (Radio-DINO) & 4{,}608 & 95\%, cap 50 & Included in screened pool & Fold-fitted components \\
Tensor & 332 & 95\% & Included in screened pool & Fold-fitted components \\
\midrule
All feature categories & 6{,}907 & Deep/tensor only & 108--126 features & 202--237 after context copies \\
\bottomrule
\end{tabular}
\caption{Feature-dimension funnel and model-input accounting. Candidate dimensions are the per-disc block counts and sum to $6{,}907$. PCA is fitted on the training fold only, for the deep and tensor blocks. The capped automatic set plus available clinical descriptors yields 108--126 features per fold; appending leave-one-disc-out within-patient context copies gives 202--237 model inputs}
\label{tab:featurefunnel}
\end{table}

\section{Additional results}
\label{app:results}
Table~\ref{tab:repeats} lists the pooled out-of-fold metrics of the main configuration for each repeated partition.

\begin{table}[H]
\centering
\footnotesize
\setlength{\tabcolsep}{2pt}
\begin{tabular}{lccccccc}
\toprule
Run & Acc & MAE & QWK & BAcc & Spearman & CCC & Acc$\pm$1 \\
\midrule
Main run (split 0, seed 1) & .806 & .226 & .873 & .774 & .888 & .875 & .971 \\
\midrule
Re-run (split 0, seed 1) & .792 & .241 & .870 & .770 & .886 & .876 & .971 \\
Split 1, seed 2 & .803 & .232 & .871 & .780 & .889 & .877 & .969 \\
Split 2, seed 3 & .789 & .243 & .869 & .765 & .888 & .876 & .970 \\
Split 3, seed 4 & .792 & .244 & .869 & .787 & .888 & .878 & .968 \\
Split 4, seed 5 & .791 & .242 & .870 & .776 & .887 & .875 & .970 \\
\midrule
Mean $\pm$ SD (5 repeats) & .793$\pm$.005 & .240$\pm$.005 & .870$\pm$.001 & .776$\pm$.009 & .888$\pm$.001 & .876$\pm$.001 & .970$\pm$.001 \\
\bottomrule
\end{tabular}
\caption{Pooled out-of-fold metrics of the main ICC$+$FDR ProtoNAM configuration over repeated patient-grouped five-fold partitions (split seed) and training seeds. The five-repeat summary excludes the original main run and includes its same-seed rerun. All metrics are recomputed from the saved out-of-fold predictions with the default $\hat p_k>0.5$ decoding}
\label{tab:repeats}
\end{table}

Table~\ref{tab:segment} splits the metrics of Fig.~\ref{fig:confusion} by segment.

\begin{figure}[H]
\centering
\includegraphics[width=0.4\columnwidth]{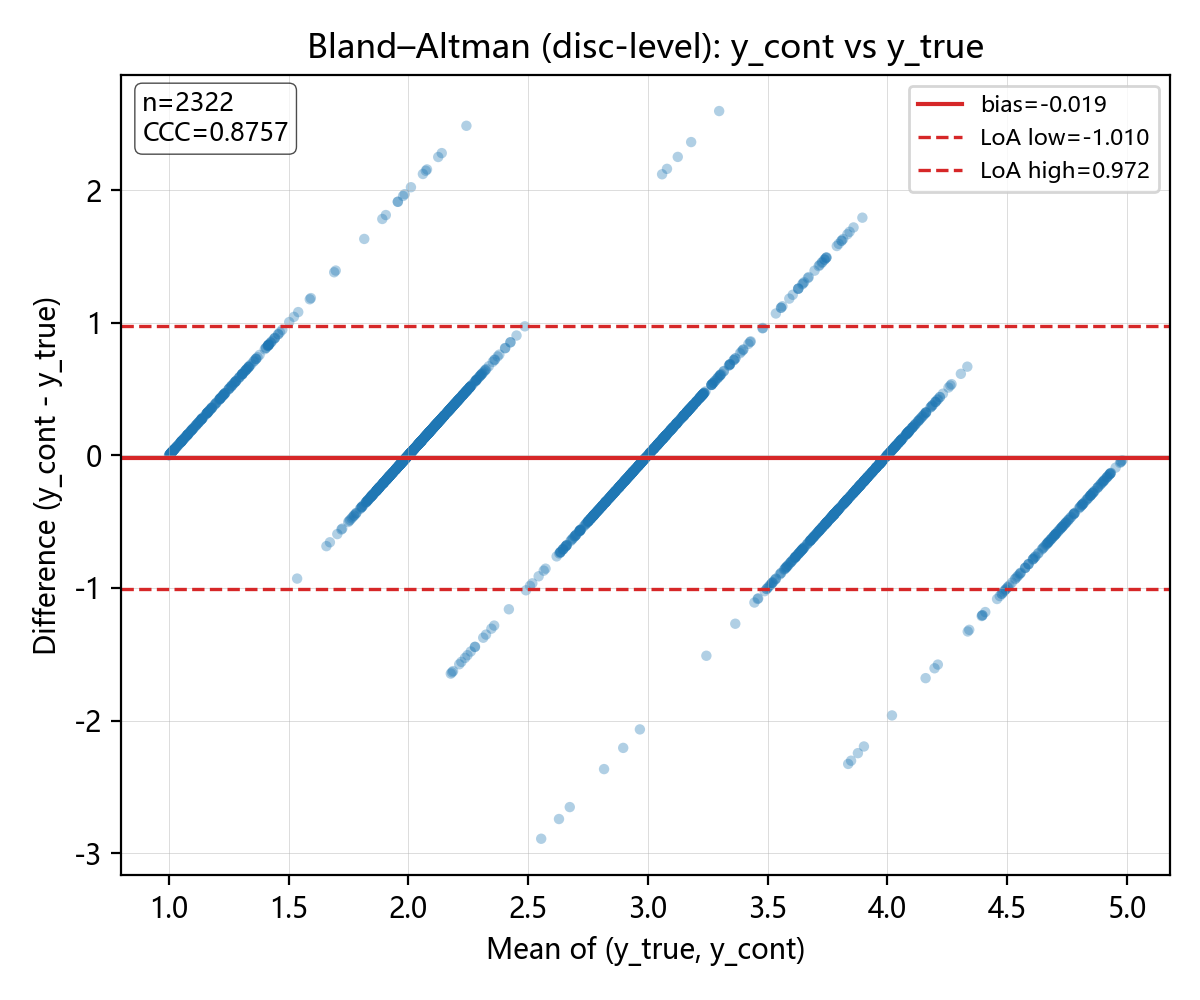}\hfill
\includegraphics[width=0.4\columnwidth]{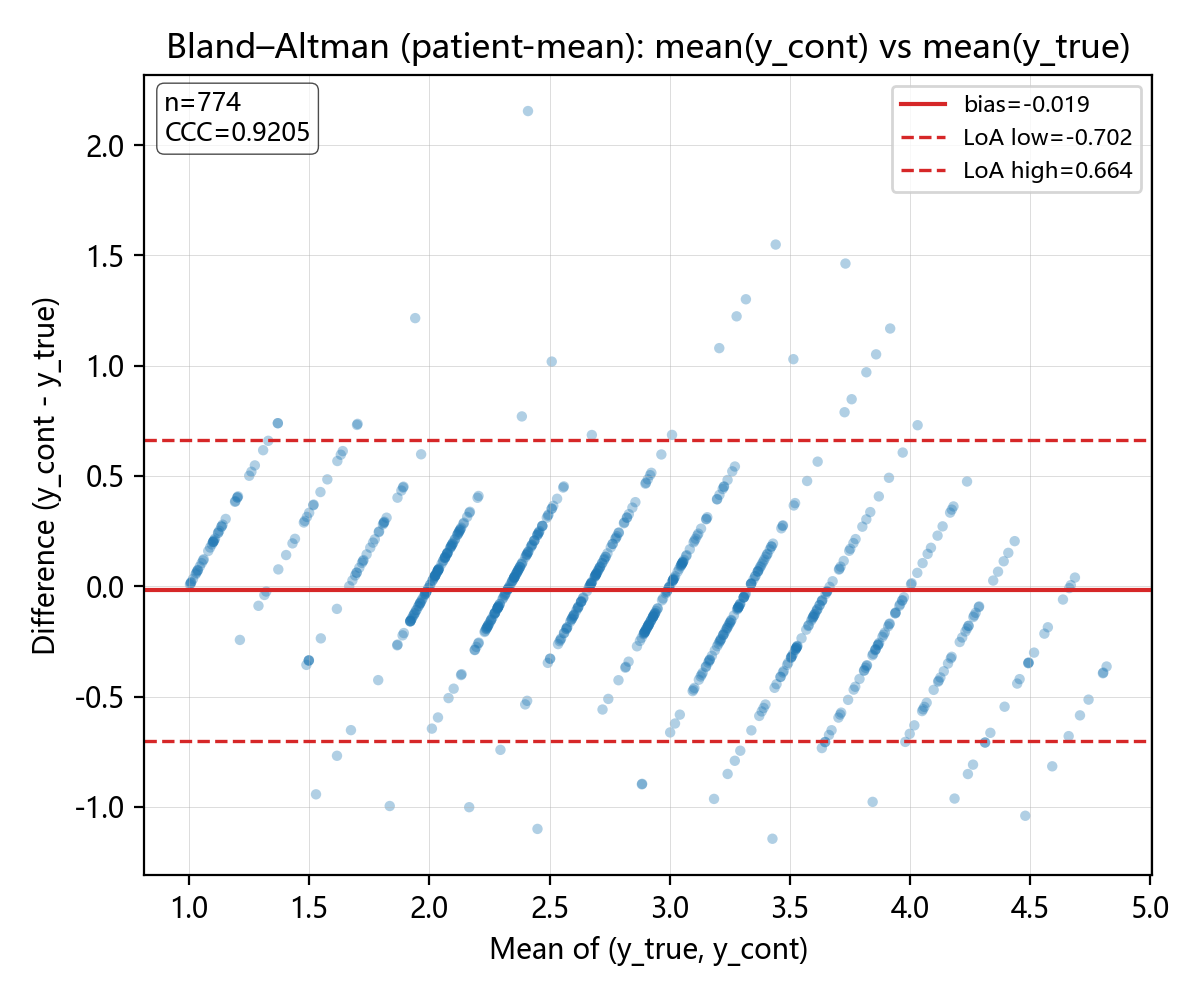}
\caption{Bland--Altman agreement of $\hat y^{\mathrm{cont}}$ against grade at disc level (left; LoA $[-1.010,0.972]$) and patient-mean level (right; LoA $[-0.702,0.664]$, CCC $0.921$). The diagonal banding at disc level arises because the reference grade is integer-valued; patient-mean averaging softens it}
\label{fig:baapp}
\end{figure}

Fig.~\ref{fig:baapp} shows the Bland--Altman analysis of the continuous score against the grade. At the disc level the bias is $-0.019$ with limits of agreement $[-1.010,0.972]$; averaging the three segments of a patient tightens the limits to $[-0.702,0.664]$ and raises the concordance correlation to $0.921$. Mean bias was close to zero, and limits of agreement were narrower after patient-level averaging.

Table~\ref{tab:perturbbreak} breaks the output-reliability measurement down by condition.

\begin{figure}[H]
	\centering
	\begin{minipage}[c]{0.4\textwidth}
		\centering
		\includegraphics[width=\linewidth]{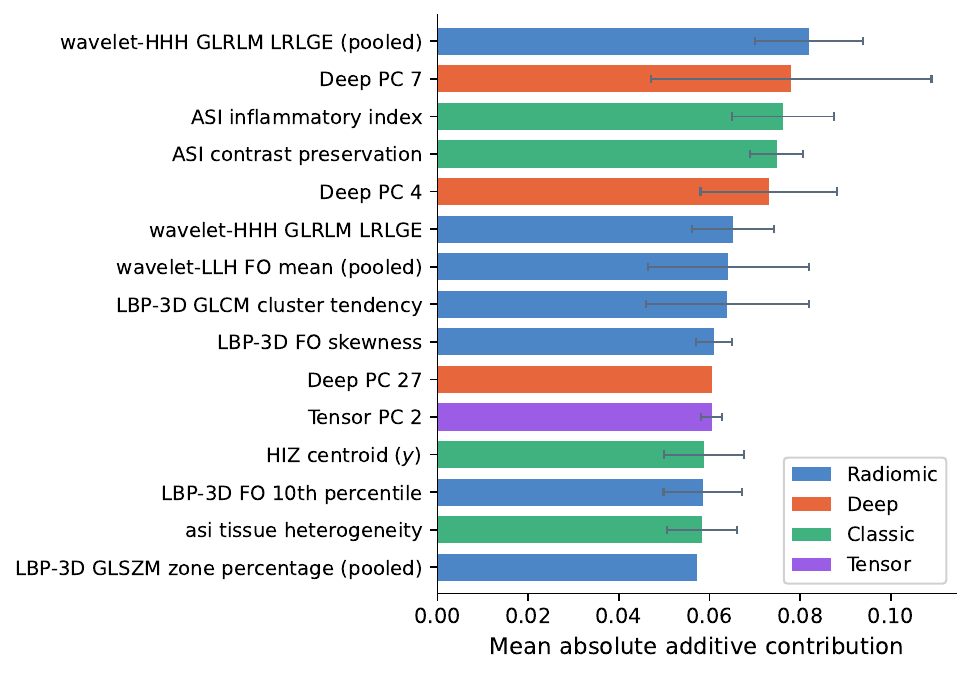}
	\end{minipage}%
	\hfill
	\begin{minipage}[c]{0.6\textwidth}
		\centering
		\includegraphics[width=0.31\linewidth]{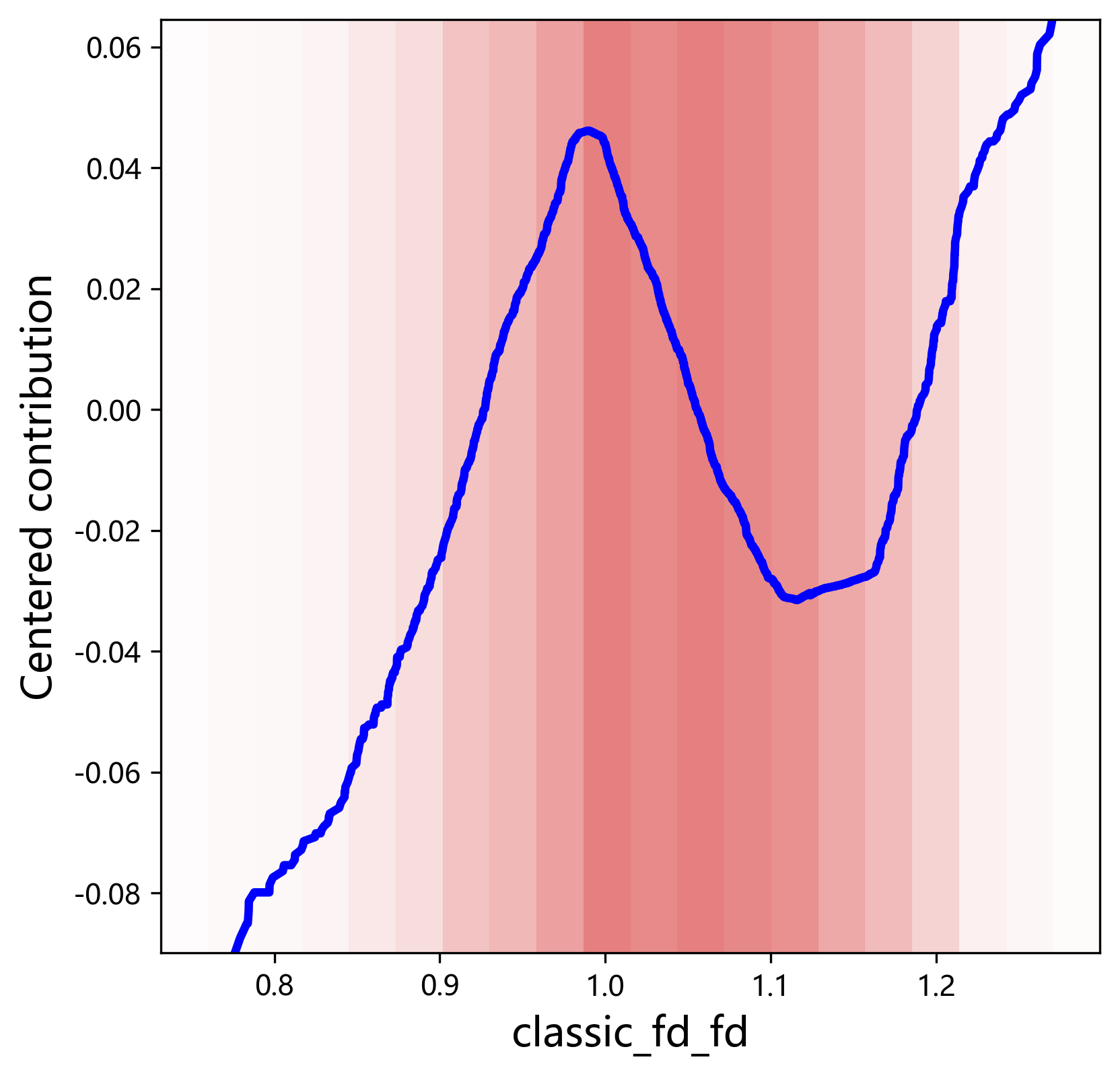}\hfill
		\includegraphics[width=0.31\linewidth]{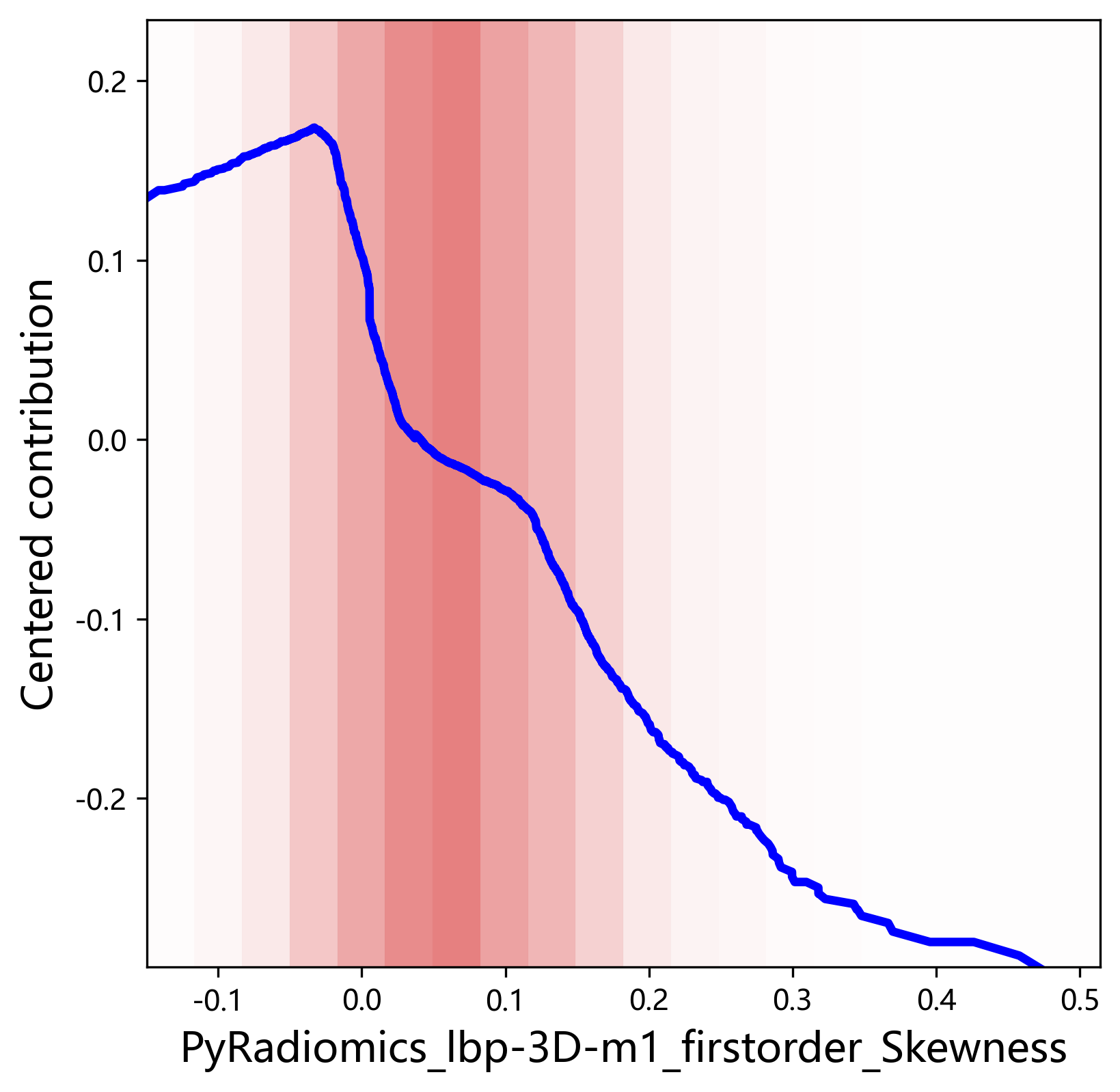}\hfill
		\includegraphics[width=0.31\linewidth]{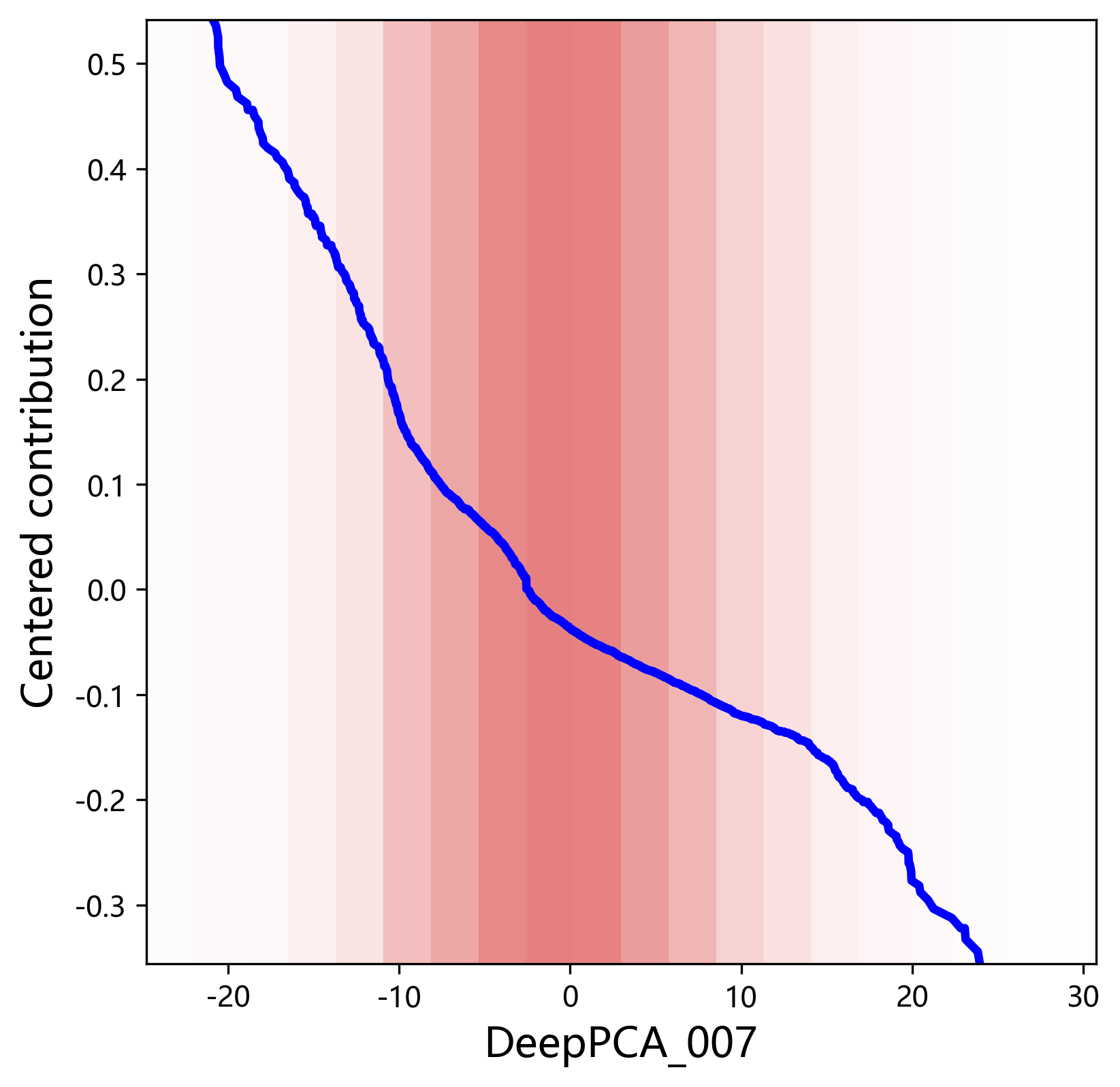}
	\end{minipage}

	\captionof{figure}{Global feature importance (mean absolute additive contribution). The top features span four single-sequence feature categories; ``(pooled)'' marks within-patient context copies}
	\label{fig:importance}

	\captionof{figure}{Additional ProtoNAM shape functions: fractal dimension (left), an LBP3D radiomic component (middle) and a deep principal component (right)}
	\label{fig:shape2}
\end{figure}

Fig.~\ref{fig:importance} and Table~\ref{tab:top} give the features with the largest mean absolute additive contribution; they span the radiomic, deep and classic feature categories.

Fig.~\ref{fig:shape2} shows radiomic and deep shape functions, none of which carries a monotonicity penalty.

\begin{figure}[H]
\centering
\includegraphics[width=0.80\columnwidth]{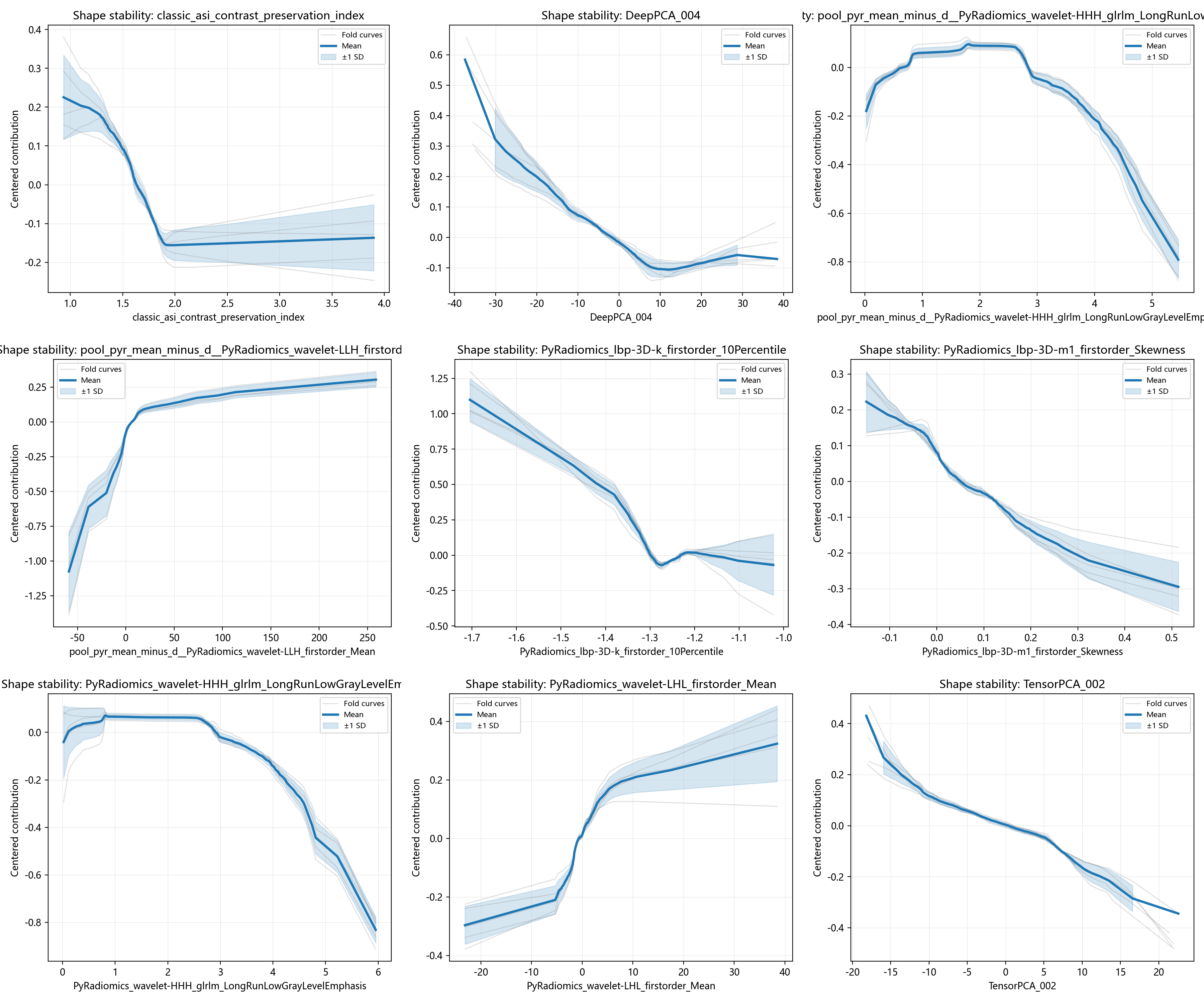}
\caption{Illustrative cross-fold shape functions. Agreement is greatest in densely sampled ranges}
\label{fig:stabapp}
\end{figure}

Agreement of illustrative cross-fold shape curves was greatest over their densely sampled ranges (Fig.~\ref{fig:stabapp}).

\begin{table}[H]
\centering
\small
\setlength{\tabcolsep}{3.5pt}
\begin{tabular}{lcccccc}
\toprule
Segment & MAE & QWK & Sp. & BAcc & CCC & Acc \\
\midrule
L3--L4 & .229 & .840 & .857 & .709 & .850 & .802 \\
L4--L5 & .227 & .884 & .895 & .780 & .882 & .798 \\
L5--S1 & .222 & .883 & .896 & .802 & .884 & .817 \\
\bottomrule
\end{tabular}
\caption{Per-segment metrics for ProtoNAM (pooled out-of-fold); L3--L4 is slightly weaker than the two caudal levels}
\label{tab:segment}
\end{table}

\begin{table}[htbp]
	\centering

		\centering
		\footnotesize
		\setlength{\tabcolsep}{2pt}
		\begin{tabular}{lcc}
			\toprule
			Perturbation & $|\Delta\hat y|$ & flips \\
			\midrule
			Dilation & .169 & .180 \\
			Gaussian noise & .183 & .198 \\
			Erosion & .219 & .218 \\
			Dilation$+$trans.$+$rot. & .223 & .220 \\
			Translation & .234 & .224 \\
			Rotation & .251 & .258 \\
			Translation$+$rotation & .253 & .255 \\
			Erosion$+$trans.$+$rot. & .320 & .319 \\
			\bottomrule
		\end{tabular}

\caption{Output-level sensitivity by perturbation type in the original run. Flips denotes the fraction changing grade under that individual perturbation}
\label{tab:perturbbreak}
\end{table}
\begin{table}[htbp]\centering
		\centering
		\footnotesize
		\setlength{\tabcolsep}{2pt}
		\begin{tabular}{lcc}
			\toprule
			Feature & Mean $|$c.$|$ & Var. \\
			\midrule
			Wavelet-HHH GLRLM LRLGE (pool) & .082 & .0149 \\
			Deep DeepPCA\_007 & .078 & .0142 \\
			Classic ASI inflammation & .076 & .0076 \\
			Classic ASI contrast-retention & .075 & .0079 \\
			Deep DeepPCA\_004 & .073 & .0084 \\
			Wavelet-HHH GLRLM LRLGE & .065 & .0107 \\
			Wavelet-LLH FO mean (pool) & .064 & .0128 \\
			LBP3D GLCM cluster tendency & .064 & .0056 \\
			LBP3D FO skewness & .061 & .0064 \\
			Deep DeepPCA\_027 & .060 & .0052 \\
			\bottomrule
		\end{tabular}

	\caption{Top-10 ProtoNAM features by mean absolute additive contribution (pooled out-of-fold; pool denotes within-patient context), spanning radiomic, deep and classic categories}
	\label{tab:top}
\end{table}

\end{document}